\documentclass{article} 
\usepackage{iclr2027_conference,times}
\usepackage{graphicx}
\usepackage{booktabs}
\usepackage{xcolor}
\usepackage{comment}
\usepackage{wrapfig}
\usepackage{float}
\usepackage{flafter}
\usepackage{placeins}

\usepackage{amsmath,amsfonts,bm}

\def\eqref#1{equation~\ref{#1}}

\def\1{\bm{1}}

\DeclareMathAlphabet{\mathsfit}{\encodingdefault}{\sfdefault}{m}{sl}
\SetMathAlphabet{\mathsfit}{bold}{\encodingdefault}{\sfdefault}{bx}{n}

\usepackage{hyperref}
\usepackage{url}

\title{Is AI Becoming an Expert Reasoner? \\[0.3em]
\large\normalfont The Evolution of Reasoning Efficiency}

\author{Natalia Fischl-Lanzoni \thanks{Correspondence to: \texttt{nfl234@mit.edu, neil\_t@mit.edu}}, Jonathan Rosenfeld, Matthias Mertens, Neil Thompson \\
MIT FutureTech, CSAIL\\
Cambridge, MA, USA \\
\texttt{\{nfl234, jonsr, mmertens, neil\_t\}@mit.edu} 
}

\newcommand{\rev}[1]{\textcolor{blue}{#1}}

\iclrfinalcopy 
\begin{document}

\maketitle

\begin{abstract}

Across physics and chess experiments, the expertise literature shows that what differentiates experts from novices is not more search but less: experts take the necessary steps while novices employ a more circuitous trial-and-error approach. We ask how the token efficiency of large reasoning models has changed over time and whether those gains reflect expert-like reasoning. We introduce the minimal human derivation, the shortest published human solution to a problem, as an expert-length milestone against which reasoning can be measured across problems and time. On 40 problems from the 2026 AIME and HMMT competitions, evaluated across 15 frontier models with repeated sampling, mean tokens per correct solution fell 8.5$\times$ across OpenAI models (o1 to GPT-6-Astra) and 4.8$\times$ across Anthropic releases (Opus 4.5 to Fable 5.1), while accuracy rose in both families. Open-weight DeepSeek releases show a smaller decline, and the trend replicates on competition physics. Excess length above the human expert solution falls 22.3--32.6\% per quarter for OpenAI and 31.7--45.4\% for Anthropic. Because proprietary reasoning traces are hidden, we turn to open-weight models to understand sources of efficiency gains. Experiments with matched pairs of models suggest larger models search less, as the expertise literature predicts, while post-training compresses prose rather than reducing search. Decomposing DeepSeek's releases shows both occurring over time. We discuss implications for capability, the token economics of AI, and chain-of-thought monitorability as reasoning approaches the length of the shortest human derivation.
\end{abstract}

\section{Introduction}

When OpenAI released o1 in December 2024, it solved complex mathematics problems no language model had solved before, but used roughly 23 times as many tokens as the shortest human solution. Twenty-one months later, GPT-6-Astra solves more of these problems using only 2.8 times as many tokens.

The human expertise literature predicts this kind of shift as a reasoner moves from novice to expert. In experiments across domains, what separates experts from novices is less search: experts recognize a problem's structure and take the necessary steps, while novices use trial and error \citep{degroot1978thought, chase1973perception, chi1981categorization}. Early reasoning models behaved like novices. They were inefficient, generating redundant solutions and unnecessarily verifying even on problems as simple as $2+3$ \citep{chen2024think}, and using 8$\times$ more tokens than non-reasoning models on the same benchmarks \citep{epoch2025outputlength}.

Reasoning efficiency has only recently begun to be measured \citep{epoch2025outputlength, du2025ockbench, reasonbench2025}. Most prior work treats efficiency as an engineering target, proposing length penalties and token budgets to compress output and reward concise solutions \citep{sui2025stop, arora2025training, aggarwal2025l1}. Instead, we treat efficiency as an evaluation in itself, asking how token efficiency has evolved across models and whether shorter traces reflect more expert-like reasoning or simply terser prose.

Understanding reasoning efficiency matters across three dimensions. First, it is a measure of capability: test-time scaling says that inference compute should scale with problem difficulty \citep{snell2024scaling}. As capability improves, the difficulty frontier moves and less inference compute is needed for the same problems. Second, tokens are the economic unit of language models, and unnecessary tokens create significant costs for both users and providers \citep{devries2023growing, luccioni2023power, fortune2026uber}. Third, since chain of thought is the primary window into a model's reasoning, reasoning length is also a question for oversight \citep{korbak2025fragile}.

We investigate efficiency gains in two parts, shaped by what we can and cannot observe. First, we measure the trend for frontier models, where reasoning traces are hidden. Measuring progress in efficiency requires a reference length, so we introduce the \emph{minimal human derivation} (MHD): the shortest published human solution to a problem, tokenized identically to model output. The MHD is how an expert writes the steps of the derivation without the search for it. We treat it as a milestone rather than a minimum, since some model traces are already shorter. On an open-weight model, the reasoning the model needs to reach the answer is of the same order as the MHD (Section~\ref{framework}), making it a sensible, human-legible reference point across problems and models. 

Second, we turn to open-weight models where we can test the expertise framework directly. We use matched pairs of models to isolate the impacts of scale and post-training on search versus prose, and decomposing DeepSeek's releases shows both contributing to efficiency gains over time. We make four contributions:

\begin{itemize}
\item We introduce the minimal human derivation (MHD), the shortest published human solution to a problem, as an expert-length milestone to evaluate reasoning efficiency across problems, models, and time. We validate it against the necessary reasoning length of open-weight traces.
\item Tokens per correct solution fell 8.5$\times$ across OpenAI releases (o1$\to$GPT-6-Astra) and 4.8$\times$ across Anthropic releases (Opus 4.5$\to$Fable 5.1) while accuracy rose. DeepSeek shows a smaller decline, with the median trace shortening 1.8$\times$, and the trend replicates in competition physics.
    \item Excess length above the MHD fell 22.3--32.6\% per quarter (OpenAI) and 31.7--45.4\% (Anthropic), where the lower bound uses only models that cannot have seen the problems.
\item Testing the expertise framework on open-weight traces reveals distinct sources of gains: larger models search less, behaving more ``expert-like'', while post-training on a fixed model compresses prose rather than reducing search. DeepSeek's releases show both over time.
\end{itemize}

\section{Related Literature}


\paragraph{Overthinking and efficient reasoning}
Early reasoning models were prone to overthinking \citep{chen2024think} and RLHF is known to inflate length \citep{singhal2023long}, partially caused by a length bias in the standard GRPO objective \citep{liu2025drgrpo, yu2025dapo}. Optimal chain-of-thought length rises with problem difficulty and falls with model capability \citep{snell2024scaling, wu2025more}. A large literature proposes interventions to shorten traces, including length-penalized rewards, inference time budgets, adaptive no-think decisions, and latent-space reasoning \citep{arora2025training, aggarwal2025l1, luo2025o1pruner, hou2025thinkprune, han2025tale, muennighoff2025s1, zhang2025adaptthink, hao2024coconut, kimi2025k15}. The price of a fixed level of benchmark performance has fallen roughly 5--10$\times$ per year through hardware, algorithmic, and deployment gains \citep{gundlach2025price, ho2024algorithmic, mertens2026secretsaucelargelanguage}. We study a complementary quantity: the number of tokens to reach a correct answer. 

\paragraph{Measuring reasoning token usage}
Epoch AI documents that output length has grown over time for both reasoning and non-reasoning models, and that reasoning token usage rises with amount of RL training \citep{epoch2025outputlength}. Their analysis ends in 2025 and captures the rising phase prior to the fall that we document. OckBench jointly scores accuracy and token usage and finds up to 5$\times$ differences in tokens between models with similar accuracy \citep{du2025ockbench}. Reasonbench shows that repeated runs of the same model on the same problem vary considerably in cost \citep{reasonbench2025}. Previous work estimates a problem's optimal token spend from the model side, using the minimum trace from repeated sampling or estimating efficiency frontiers \citep{pu2025thoughtterminatorbenchmarkingcalibratingmitigating, gao2025faroptimalreasoningefficiency}. We instead use a human reference: it reflects how an expert reasons, it is legible, and it is the same for every model.


\paragraph{Chain of thought monitorability}

The chain of thought is currently the primary interface for inspecting a reasoning model's process, and \citet{korbak2025fragile} argue that monitorability is valuable but fragile under training pressure. \citet{baker2025monitoring} find that penalizing undesirable content in the
chain of thought teaches models to hide intent rather than abandon it, and \citet{guan2025monitorability} report that monitors perform better on longer chains of thought. We connect these concerns to a measured trend: the efficiency gains we document may carry a cost to oversight (Section~\ref{sec:discussion}).

\section{A Framework for Reasoning Efficiency}
\label{framework}

\paragraph{A Search Framework for Model Problem Solving}

\begin{figure}[!htb]
    \centering
    \includegraphics[width=0.45\linewidth]{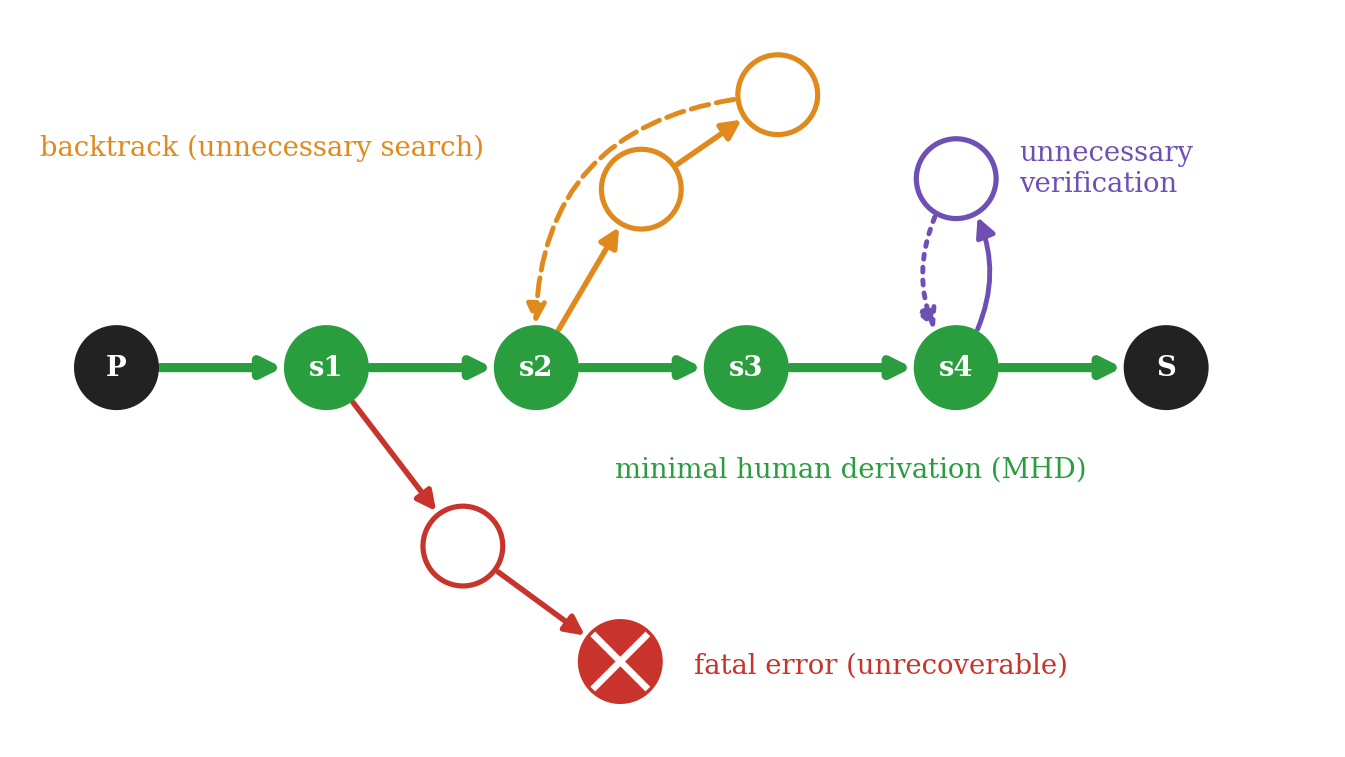}
    \caption{Reasoning as search. Nodes are intermediate problem states; edges are reasoning steps. The green path from the problem $P$ to the solution $S$ is the \emph{minimal human derivation} (MHD): the shortest known sequence of necessary steps. A \emph{fatal error} (red) leaves the solution subspace after $s_1$ and is unrecoverable. A \emph{backtrack} (orange) explores off-path nodes from $s_2$ before returning (``wait, let me reconsider''). A \emph{verification} (purple) re-derives $s_4$ without adding a new step.}
    \label{fig:search_graph}
\end{figure}

Our approach is inspired by \citet{newell1972human}, who built a model of human reasoning behavior from think-aloud transcripts, the closest human analog to a chain of thought. They model problem solving as search through a problem space: a set of states, operators that transform one state to the next, and a goal state. Solving a problem is finding a path from the initial state to the goal. Our assumption is not that models solve problems exactly as humans do; rather we utilize the insights from \citet{newell1972human} to provide definitions of necessary steps and removable search. As illustrated in  Figure~\ref{fig:search_graph},  we treat a reasoning trace as a walk on a directed graph from problem $P$ to solution $S$. Nodes are intermediate states of the derivation, edges are reasoning steps that move from one state to the next. A correct solution is a walk that reaches $S$, the green walk in Figure~\ref{fig:search_graph}, while a walk into a region from which $S$ is unreachable is a \emph{fatal error}, the red node, and yields an incorrect attempt.  

\paragraph{Experts Search Less}

How does search change as a solver becomes more capable? The expertise literature gives us a consistent answer: experts search less, not more. \citet{degroot1978thought} found that grandmasters do not search deeper or more extensively than weaker players; they consider better candidate moves from the start, which \citet{chase1973perception} traced to superior pattern recognition. Expert physicists work forward from the givens towards an answer, while novices proceed backwards through trial and error and take many more steps \citep{larkin1980expert}. 
Across domains, increased skill results in the number of steps being closer to the necessary ones (the green walk in Figure~\ref{fig:search_graph}), while novices detour and explore.

Applying this to models, a correct trace decomposes into the steps a solution requires and \emph{removable search}: steps that can be removed with the solution intact \citep{nikankin2026reasoningmodelsknowwhats}. Early reasoning models exhibited the same detours as novices: they backtracked from wrong steps (``wait, let me reconsider''; \citealp{deepseek2025r1}; the orange node in Figure~\ref{fig:search_graph}). They also re-verified steps already established and generated redundant solution attempts (\citealp{gandhi2025cognitive, chen2024think}; the purple loop). Further, they were verbose, wrapping each step in explanatory text \citep{singhal2023long}. Removing any of these leaves the green walk in Figure~\ref{fig:search_graph} unchanged. This framework therefore predicts that as models become more capable, their traces should shorten towards necessary steps, and they should vary less across repeated attempts of the same problem as they converge to an efficient solution. 

\paragraph{The Minimal Human Derivation}

The above framework motivates our empirical anchor, the \emph{minimal human derivation} (MHD): for each problem, the shortest known human derivation, tokenized with a model's respective tokenizer. The MHD approximates the green path in Figure~\ref{fig:search_graph}. It is a post-hoc write-up rather than a record of the solver's process, so it records the steps of a solution rather than the search for one. It includes search within the derivation, such as ruling out cases, but not the search for the derivation --- any strategies tried and abandoned. We treat the MHD as a milestone rather than a minimum: it is the length at which a human expert writes down a complete solution, and some model traces are already shorter. Length above the MHD, $E = L - \mathrm{MHD}$, can include search, verification, and exposition; Section~\ref{sec:casestudies} measures how much of each.

The MHD is a meaningful milestone only when search for a derivation is reducible, that is, when a solver who recognizes a problem's structure can proceed directly. We therefore study competition problems, which are designed to be solved under time pressure by experts who can often find derivations directly. In contrast, problems answered by look-up have no derivation to measure, and on problems where search for a derivation is irreducible, traces would level off above the MHD (Section~\ref{sec:limitations}). The MHD is not a lower bound: published solutions may include exposition a minimal derivation does not need, and a small fraction of frontier traces already fall below it (Section~\ref{Astra}). The truly shortest derivation may be neither observable nor desirable, since model outputs should remain comprehensible for human monitors.


\begin{wrapfigure}[22]{r}{0.36\linewidth}
    \centering
        \vspace{-12pt}

    \includegraphics[width=\linewidth]{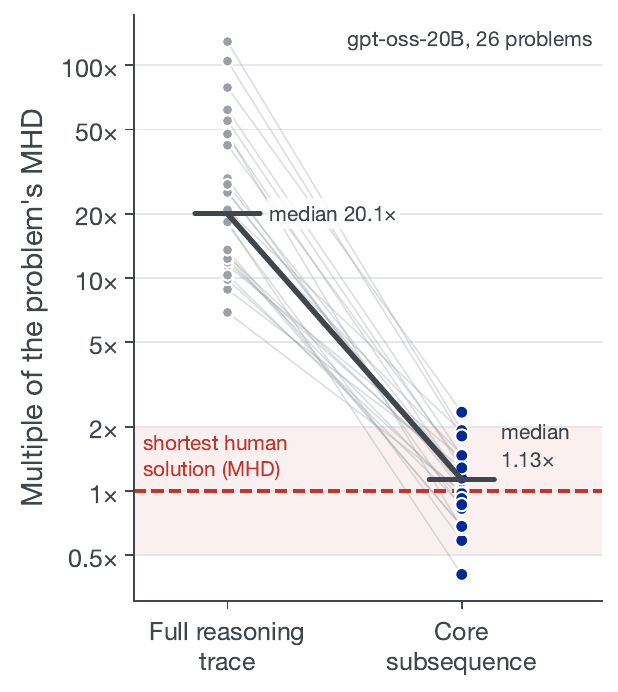}
\caption{Core subsequences of gpt-oss-20B traces are about the length of the MHD. One line per problem, as multiples of that problem's MHD (log scale).}
    \label{fig:pruning}
        \vspace{-10pt}
\end{wrapfigure}

\paragraph{Is the MHD the right scale?} On open-weight models we can check the MHD against the model's core reasoning trace. Following \citet{nikankin2026reasoningmodelsknowwhats}, we prune each correct gpt-oss-20B trace to a core subsequence --- the shortest trace in which the model still reaches the correct answer.\footnote{A core subsequence must let the model recover the correct answer with no further reasoning (sufficiency $\geq 0.8$) and remain probable under the model (attainability $\geq 0.8$, a normalized perplexity score). We use the 26 problems that ask for the answer directly without an extra derivation step.} Across 26 problems from our sample, full traces are a median 20.1$\times$ the MHD while the core subsequence is 1.13$\times$ (Figure~\ref{fig:pruning}). Core length is also correlated with the MHD across problems (Spearman $\rho = 0.60$), although the MHD is not used in the pruning. This suggests that a problem has a core of necessary steps of roughly the MHD's size, for humans and models alike, and that on this model nearly all length above the MHD is removable. We use the MHD rather than the core subsequence as our reference because it can be measured for proprietary models, is human-legible (whereas a core subsequence reads as a scratchpad) and is written by an expert. The check covers one model family, so we treat it as support that the MHD is on the right order of magnitude for models as well, not as a measurement of every model's necessary steps.

\section{Benchmark and Results}
\label{empirical}

\paragraph{Problem Set Construction}
The expertise literature compares experts and novices on the same problems: what distinguishes them is not whether they solve a problem but how directly they find its solution. We follow the same design, holding the problem set fixed across releases to identify the within-problem trend. The problems must also fall within the scope of Section~\ref{framework}, which competition mathematics does by design, and the short closed-form answers make correctness unambiguous. Our problem set is 40 math problems from the 2026 American Invitational Mathematics Examination (AIME I and II) and the February 2026 Harvard-MIT Mathematics Tournament (HMMT) labeled as medium, hard, or very hard by position within the contest (early AIME, late AIME, and HMMT respectively). We extend our analysis to competition physics in Appendix~\ref{app:physics}. Because we study efficiency rather than accuracy, we select problems that models across the timeline can mostly solve, with accuracy ranging from 70\% (o1) to 100\% (GPT-5.6-sol) among the frontier models. We estimate on correct attempts: a fatal error never reaches the solution (Figure~\ref{fig:search_graph}), so it has no derivation to compare against the MHD.

The competitions also postdate the training cutoffs of most of our models. The four newest models (Fable 5.1, Opus 5, GPT-5.6-sol, and GPT-6-Astra) have training cutoff dates after these competitions, in GPT-5.6-sol's case two days after the problems were posted, so Figure~\ref{fig:precutoff} re-estimates the trend on the eleven models trained before then. Our estimates therefore characterize efficiency on a fixed set of problems solvable across the whole period; efficiency at each release's own frontier is a different question, and one that matters for aggregate cost, since users push models toward their frontier.

\paragraph{Measuring the Expert Solution} For each problem, we take the human-written solutions posted on the Art of Problem Solving (AoPS) Wiki and HMMT's official solutions. Problems have 1--8 posted solutions (median 2.5; 28 of 40 have at least two), and within a problem the longest is 1.1--4.9$\times$ the shortest. We take the shortest as the minimal human derivation. We tokenize each solution with the tokenizer of the model it is compared against.\footnote{Anthropic reports changing their tokenizer starting with Opus 4.7 --- we use the corresponding tokenizer for each model.} 

\paragraph{Model Evaluations}

We measure a trace's length, $L$, as the completion tokens reported by each model provider's API, including both reasoning and final answer tokens, which is what users are billed for. We therefore measure token efficiency, not compute efficiency: a larger model can use fewer tokens but more compute per token. Compute is unobservable for closed models; for the open-weight pairs in Section 6, we report both. We run every model at ``medium'' reasoning effort (Appendix~\ref{app:serving}) with a 40,000 token cap\footnote{1.2\% of trials reached the 40k-token cap, concentrated in early high-token models.}. The efficiency trend holds across effort settings (Figure~\ref{fig:effort}). DeepSeek traces are longer, so we use a 64{,}000-token cap for that series, with V4 Pro at high effort (serving details and a maximum-effort replication are in Appendix~\ref{app:deepseek}). Each problem is attempted $k=8$ times per model, and $k=32$ times for the hard-but-doable subset described below.

\begin{figure}[!tbp]
    \centering
    \includegraphics[width=0.8\linewidth]{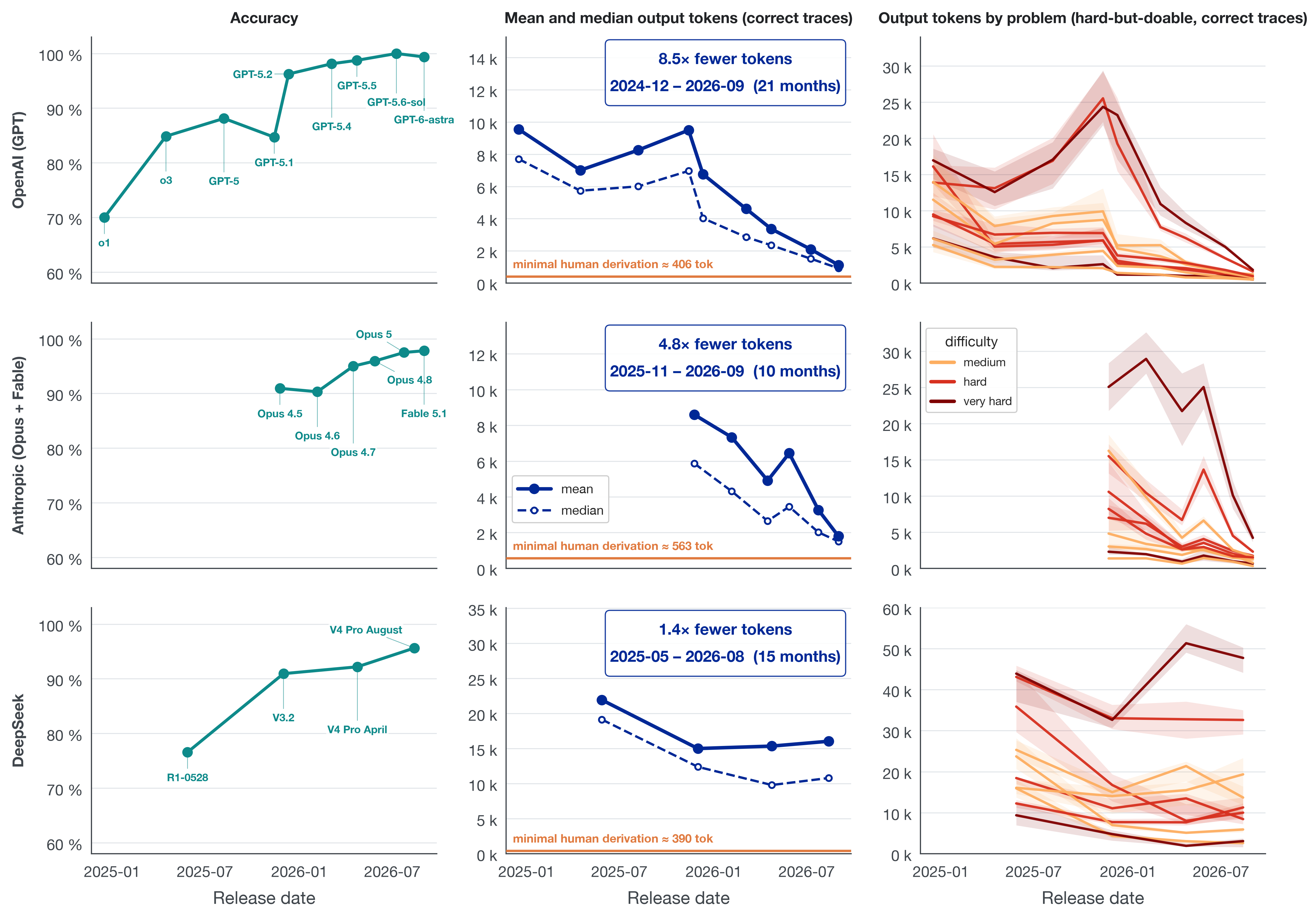}
    \caption{Reasoning efficiency gains over time for frontier model releases from OpenAI, Anthropic and DeepSeek, measured on 40 competition problems. \textbf{Left:} accuracy on the entire problem set, in teal. \textbf{Middle:} Mean and median output tokens (reasoning and answer) over correct traces, $k=8$ attempts per problem. The orange horizontal line is the mean length of the minimal human derivation, tokenized per family.
    \textbf{Right:} A ``hard-but-doable'' subset of 10 problems at $k=32$ attempts per problem, showing the per-problem median and interquartile range. Colors indicate difficulty, labeled by position within the contest.}
    \label{fig:fig1}
\end{figure}

\paragraph{Efficiency gains over time}
Figure~\ref{fig:fig1} shows the trend. Accuracy (left) rises from 70\% for o1 to 100\% for GPT-5.6-sol, so efficiency gains do not come with an accuracy tradeoff. Anthropic deprecated its early reasoning models, so its series begins with Opus 4.5 (November 2025). Mean tokens per correct solution (middle) fell from $\approx$9,500 (o1) to $\approx$1,100 (GPT-6-Astra), an $8.5\times$ reduction over twenty-one months, and from $\approx$8,600 (Opus 4.5) to $\approx$1,800 (Fable 5.1), a $4.8\times$ reduction over ten months. Relative to the average MHD (orange line; $\approx$406 tokens under OpenAI's tokenizer and $\approx$563 under Anthropic's current one), mean traces fell from roughly $23\times$ to $2.8\times$ for OpenAI and from $19\times$ to $3.2\times$ for Anthropic. Longer attempts are more often incorrect \citep{su2025underthinkingoverthinkingempiricalstudy}, so selecting on correctness can make traces appear shorter. It does not explain the decline: on all attempts the decline is even larger ($10.9\times$ and $5.6\times$; Figure~\ref{fig:app_fig2}). The trend replicates on 15 olympiad-level physics problems for both families, at a similar rate and with the same release-to-release pattern (Appendix~\ref{app:physics}).

The right panel examines the distribution of attempts within problem. We select 10 \emph{hard-but-doable} problems, those with at least an 85\% average solve rate across models, so that every model contributes correct attempts. We resample each $k=32$ times (Figure~\ref{fig:hardbutdoable}). Both the mean and the within-problem variance fall, at every difficulty level. The coefficient of variation also falls (Figure~\ref{fig:cv}), showing that shrinking variance is not simply a consequence of shorter traces. This is consistent with Section~\ref{framework}: as search improves, attempts converge to a more direct path rather than more variable trial and error. We cannot inspect proprietary reasoning traces, but the joint decline in mean and variance is consistent with removable search shrinking.

\paragraph{DeepSeek} The open-weight DeepSeek series (bottom row of Figure~\ref{fig:fig1}) follows the same direction but differs in shape. Accuracy rises from 77\% to 96\%, and the median trace shortens $1.8\times$ from R1 to V4 Pro (August). The mean falls only $1.4\times$ and has been flat since V3.2, because traces on the hardest problems lengthened (right panel). DeepSeek also remains far from the MHD, at roughly $40\times$ against about $3\times$ for the latest proprietary models. Section~\ref{sec:casestudies} examines what its traces consist of.

\section{Modeling Efficiency Gains}
\label{sec:forecast}

To estimate how fast reasoning above the MHD has declined, let $i$ index model within a family (ordered by release), $j$ index problem, $t = 1,\dots,k$ index repeated attempts. Let $L_{ijt}$ denote the completion-token count of attempt $t$ by model $i$ on problem $j$, and let $\mathrm{MHD}_j$ denote the token length of the minimal human derivation for problem $j$. Excess length is $E_{ijt} = L_{ijt} - \mathrm{MHD}_j$. Throughout, we condition on correct attempts, so that $E_{ijt}$ measures the excess cost of a solution rather than a failure.

We estimate
\begin{equation}
  \log\!\big(L_{ijt}-\mathrm{MHD}_j\big) \;=\; \alpha_j \;+\; \beta\, m_i \;+\; \varepsilon_{ijt},
  \label{eq:decay}
\end{equation}

where $m_i$ is model $i$'s release date in months and $\alpha_j$ is a problem fixed effect. Subtracting $\mathrm{MHD}_j$ makes length decay toward a problem's own expert solution rather than an impossible zero-token solution. We take logs because efficiency gains are plausibly proportional: each generation removes a fraction of the remaining excess. The log also stabilizes variance across problems of very different lengths. Problem fixed effects absorb intrinsic differences in per-problem difficulty. We use a monthly time index because releases are unevenly spaced (roughly quarterly, sometimes shorter), and we estimate within model family, as providers standardize reasoning settings and tokenizers differently. $\beta$ is the monthly proportional rate at which the gap to the expert solution closes; we report it as an equivalent quarterly decline, $1 - e^{3\beta}$ and the half-life $-\ln 2 / \beta$. Standard errors are wild cluster bootstrapped by model.

Since the logarithm requires $E_{ijt} > 0$, we exclude the 0.7\% (32 of 4,435) of correct traces that fall at or below the MHD which are concentrated in the recent models. 10 come from GPT-6-Astra (9 below the MHD, 2.8\% of its correct traces, and one exactly at it), 8 from Opus 4.7 (2.6\% of correct traces), and 14 from Fable 5.1 (4.5\% of correct traces). We analyze below-MHD traces further below.

\begin{figure}[!t]
    \centering
    \includegraphics[width=0.9\linewidth]{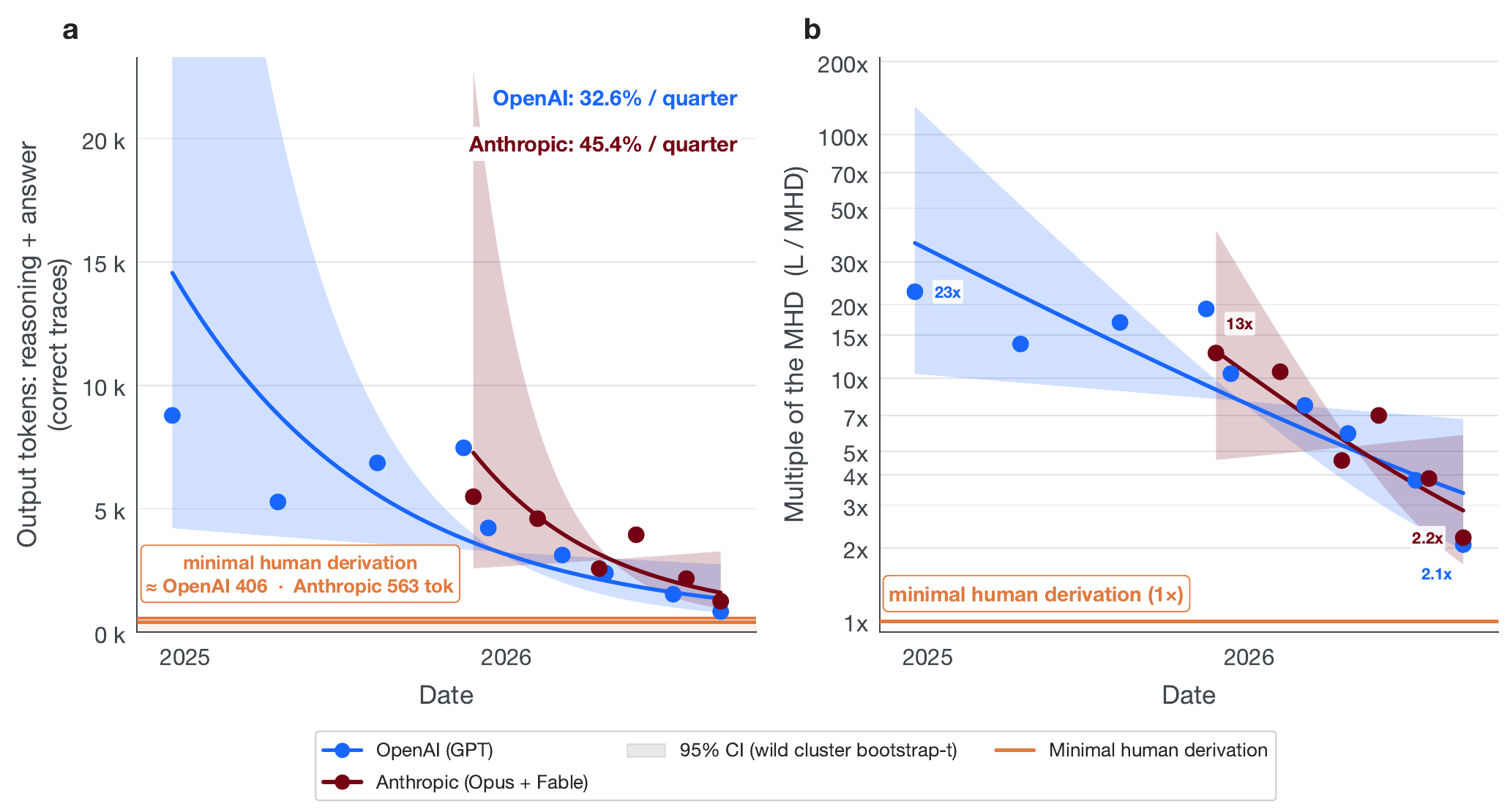}
\caption{Reasoning length declines toward the minimal human derivation for OpenAI (o1$\to$GPT-6-Astra) and Anthropic (Opus 4.5$\to$Fable 5.1). \textbf{Panel a: }Dots are per-model geometric means over correct traces, in output tokens and \textbf{Panel b: }as a multiple of each problem's MHD. The first and last model of each family are labeled. Solid curves are the fit to Eq.~\ref{eq:decay}, shaded bands are 95\% intervals from the wild cluster bootstrap-t on the slope (Webb weights), consistent with the $p$-values in Table~\ref{tab:decay}. Bands widen at the beginning of each series, where fewer models constrain the fit.}
    \label{fig:fig4_forecast}
\end{figure}

\begin{table}[!bp]
\centering
\begin{tabular}{lcccc}
\toprule
 & \multicolumn{2}{c}{OpenAI (GPT)} & \multicolumn{2}{c}{Anthropic (Opus + Fable)} \\
\cmidrule{2-3}\cmidrule{4-5}
 & All models & Pre-cutoff & All models & Pre-cutoff \\
\midrule
Release month & $-0.132$ & $-0.084$ & $-0.202$ & $-0.127$ \\
 & $(0.025)$ & $(0.014)$ & $(0.035)$ & $(0.045)$ \\
\addlinespace
Problem fixed effects & Yes (40) & Yes (40) & Yes (40) & Yes (40) \\
Observations & $2{,}610$ & $1{,}982$ & $1{,}793$ & $1{,}182$ \\
Model clusters & $9$ & $7$ & $6$ & $4$ \\
Bootstrap-$t$ $p$ & $0.025$ & $0.055$ & $0.068$ & $0.085$ \\
\midrule
Quarterly reduction & $32.6\%$ & $22.3\%$ & $45.4\%$ & $31.7\%$ \\
Half-life (months) & $5.3$ & $8.3$ & $3.4$ & $5.5$ \\
\bottomrule
\end{tabular}

\vspace{3pt}
\caption{Excess length declines with release date. OLS regressions of $\log(L_{ijt}-\mathrm{MHD}_j)$ on release month with problem fixed effects, on correct attempts, for all models and for the pre-cutoff subsample whose training cutoffs predate the competitions. Wild-cluster-bootstrap standard errors (clustered by model) in parentheses; bootstrap-$t$ $p$-values from 9{,}999 replications with Webb weights. Quarterly reduction $=1-e^{3\hat\beta}$; half-life $=-\ln 2/\hat\beta$.}
\label{tab:decay}
\end{table}

Excess over the MHD decays at $32.6\%$ per quarter for OpenAI models, a half-life of $5.3$ months. For Anthropic, we find a decay rate of $45.4\%$ per quarter and a half-life of $3.4$ months. 
These are estimates from a short series and carry considerable uncertainty; the Anthropic coefficient in particular is significant only at the 10\% level (bootstrap $p=0.068$). We do not make claims about whether the Anthropic trend is faster than OpenAI; their 95\% confidence intervals overlap.

Restricting to models with cutoffs before the competitions gives 22.3\% per quarter for OpenAI and 31.7\% for Anthropic (pre-cutoff columns of Table~\ref{tab:decay}; Figure~\ref{fig:precutoff}). We report both as bounds, since the gap is some combination of acceleration and contamination we cannot separate; the lower bound is conservative because early GPT releases did not target efficiency, visible in the flatter early segment of Figure~\ref{fig:fig1}. Dropping any single model leaves the decline intact, though the newest model in each family is the most influential (Table~\ref{tab:leaveoneout}).

\paragraph{Reaching the Minimal Human Derivation}
\label{Astra}

The pace of reasoning model efficiency shows most clearly at the frontier (Figure~\ref{fig:latent}). Nearly two years ago, the best reasoning model used roughly $23\times$ the shortest human derivation. Today, 14\% of GPT-6-Astra's correct solutions are shorter than the \emph{average} published expert solution, and 2.8\% are shorter than the MHD; the comparable numbers for Fable 5.1 are 16\% and 4.5\%. The two models get there differently. Astra emits a thinking block on every sub-MHD trace,\footnote{Astra's release was accompanied by reports of a recurrent-depth architecture \citep{efrati2026astra}, which would allow computation in latent space rather than in tokens \citep{hao2024coconut}. If so, its token counts would understate its reasoning; we cannot verify this from the API.} while Fable 5.1 emits no thinking tokens on about a quarter of correct attempts and derives the solution directly in the answer block.\footnote{We hand checked 29 sub-MHD traces that write a derivation in the answer block and the derivation is correct in 28. The remaining trace has a small sign error.} All but one of Fable 5.1's sub-MHD traces are of this kind.

\section{Sources of Efficiency Gains}
\label{sec:casestudies}

\paragraph{Scale and post-training}

The set of reasoning models is still too small for large-scale time-series analysis to estimate contributions of pre-training and post-training on efficiency. Instead, we examine matched pairs of open-weight models that vary one lever at a time. For scale, we compare gpt-oss-20B with gpt-oss-120B released in August 2025, two mixture-of-experts models (21B and 117B total parameters, 3.6B and 5.1B active per token) trained with the same recipe according to their model card, although OpenAI does not expose details \citep{openaioss}. For post-training, we examine GLM 5.2 (released June 2026) to GLM 5.3 (August 2026); both have 744B total, 40B active parameters. Z.ai states that GLM 5.3 and 5.2 share a base model \citep{zai2026glm53}, with 5.3 having gone through much more extensive RL post-training. Both pairs are run at matched effort settings within pair (medium for gpt-oss, high for GLM, which offers no medium setting) so trace lengths are comparable within family but not across the two pairs. 

Both scale and post-training contribute to efficiency gains in Figure~\ref{fig:mechanism}. Accuracy rises modestly (68\% to 74\% and 83\% to 86\%), and mean tokens per correct solution falls 1.7$\times$ in both ($7{,}842\to4{,}693$ tokens for scale and $14{,}241\to8{,}539$ for post-training). The within-problem distributions differ, however. Scale compresses the whole distribution, narrowing the interquartile range on all 10 hard-but-doable problems, and the median moves down with it. Post-training lowers the mean without tightening the distribution; the coefficient of variation rises from $0.35$ to $0.53$, so run-to-run variability becomes proportionally larger even as the mean shortens.

\paragraph{Inside the traces}

\begin{table}[!bp]
    \centering
    \small
\begin{tabular}{lcccc}
\toprule
 & \multicolumn{2}{c}{Scale} & \multicolumn{2}{c}{Post-training} \\
\cmidrule{2-3}\cmidrule{4-5}
 & gpt-oss-20B & gpt-oss-120B & GLM 5.2 & GLM 5.3 \\
\midrule
Verification, per trace & $9.07$ & $4.59$ & $12.24$ & $9.28$ \\
Verification, per 10k reasoning tokens & $13.39$ & $11.83$ & $9.33$ & $12.99$ \\
Backtracking, per trace & $2.35$ & $1.39$ & $1.57$ & $2.28$ \\
Backtracking, per 10k reasoning tokens & $3.46$ & $3.57$ & $1.20$ & $3.19$ \\
\addlinespace
Mean reasoning tokens & $6{,}775$ & $3{,}879$ & $13{,}112$ & $7{,}146$ \\
Median reasoning tokens & $4{,}509$ & $2{,}850$ & $10{,}074$ & $2{,}862$ \\
Correct traces judged & $214$ & $236$ & $264$ & $267$ \\
\bottomrule
\end{tabular}
\caption{Verification and backtracking markers per correct trace and per 10k reasoning tokens, from the LLM judges. Token figures are reasoning tokens only. All rows use the same judged correct traces: the 15 traces on which the judge exceeded its output limit are excluded from both behaviors (Appendix~\ref{app:judge}).}
\label{tab:behaviors}
\end{table}

To test whether these gains reflect less search or terser prose, we count two behaviors that correspond to search in our framework: verification (the purple loop in Figure~\ref{fig:search_graph}), using the prompt of \citet{gandhi2025cognitive}, and backtracking (the orange node), using a prompt of our own,\footnote{The backtracking prompt of \citet{gandhi2025cognitive} counts expressions of doubt as backtracks; in our framework doubt that ends by confirming a step is verification, so we count as a backtrack only an approach that is tried and then abandoned. Manual checks on 20 traces per behavior (Appendix~\ref{app:judge}) show backtracking counts typically within 1--2 of human counts, with no bias across models, verification counts match human counts on 12/20 traces and otherwise overcount by splitting single checks into 2--3 pieces (as the boundary between separate verifications is fuzzy), without changing any relative comparison across models.} each applied by an LLM judge to whole traces. Table~\ref{tab:behaviors} reports both per correct trace and per 10k reasoning tokens. 

With scale ($5.6\times$ more total parameters, $1.4\times$ more active per token), verifications per trace fall 49\% and backtracks 41\% in a trace 43\% shorter, so their density per 10k tokens is roughly unchanged. The larger model reaches the same answer with roughly half as many detours---consistent with the expertise prediction that capability reduces search. Because each token costs roughly $1.4\times$ the compute, however, compute per correct solution falls by only about a fifth.

Post-training behaves differently. From GLM 5.2 to 5.3, mean reasoning tokens fall 46\% (the median 72\%)\footnote{Figure~\ref{fig:mechanism} shows reasoning and answer, hence the differing numbers.} while verifications per trace fall only 24\% and backtracks per trace \emph{rise} 45\%, so the density of both rises. Rather than reducing search, post-training compresses prose: 5.3 searches at least as much as 5.2 but writes far less around it, consistent with our finding that the variance does not fall with the mean. Because the GLM models share an architecture, compute per correct solution falls in proportion to tokens (46\%). GLM 5.3 also attempts to recall an answer before deriving on 30\% of traces, but the recalled answer is never correct and never replaces the derivation (Appendix~\ref{app:glm_recall}). Together, the two pairs separate the mechanisms: scale reduces search, while post-training compresses prose.

\begin{table}[!bp]
    \centering
    \small
\begin{tabular}{lcccc}
\toprule
 & R1-0528 & V3.2 & V4 Pro & V4 Pro \\
 & \footnotesize May 2025 & \footnotesize Dec 2025 & \footnotesize Apr 2026 & \footnotesize Aug 2026 \\
\midrule
\multicolumn{5}{l}{\emph{Tokens per trace}} \\
\quad Full trace & $21{,}833$ & $14{,}007$ & $12{,}080$ & $14{,}237$ \\
\quad Path to the answer & $11{,}663$ & $8{,}347$ & $5{,}789$ & $4{,}012$ \\
\quad Backtracking & $2{,}975$ & $2{,}532$ & $1{,}417$ & $1{,}582$ \\
\quad Verification & $1{,}453$ & $689$ & $717$ & $331$ \\
\quad After the answer & $5{,}742$ & $2{,}439$ & $4{,}157$ & $8{,}312$ \\
\addlinespace
\multicolumn{5}{l}{\emph{Spans per trace}} \\
\quad Backtracking & $3.34$ & $2.07$ & $1.36$ & $1.48$ \\
\quad Verification & $3.27$ & $1.63$ & $1.74$ & $0.84$ \\
\addlinespace
Path to the answer, multiple of the MHD & $34.1$ & $25.0$ & $16.2$ & $12.0$ \\
\bottomrule
\end{tabular}

\caption{Composition of DeepSeek reasoning traces across four releases: means over the 34 competition problems that every release solves at least three times, three traces per problem (102 traces per release). The path to the answer is the text before the answer line that is not labeled as backtracking or verification; the four parts sum to the full trace. Method details and the judge prompt are in Appendix~\ref{app:prune}. A separate reader model given only the path to the answer recovers the answer in 155 of 157 traces where the check is informative (Appendix~\ref{app:reader}).}
    \label{tab:deepseek_decomp}
\end{table}

\paragraph{Testing the expertise hypothesis}
To see whether models over time are behaving more ``expert-like'' or simply writing terser prose, we decompose DeepSeek traces across four model releases (Table~\ref{tab:deepseek_decomp}). An LLM judge labels spans before the answer as \emph{backtracking} or \emph{verification}. Text \emph{after the answer} is counted separately. What remains is the \emph{path to the answer}, a derivation from which a second model can recover the answer.

We find evidence for both hypotheses. Models abandon fewer approaches: backtracking spans per trace fall from 3.3 in R1 to 1.5 in V4 Pro, and the number of backtracking tokens roughly halves. Verification before the answer shows the same pattern, falling from 3.3 to 0.8 spans per trace. The count of backtracks falls with each new model generation, including from V3.2 to V4 Pro, a new base model with roughly 2.4$\times$ the total parameters (1.3$\times$ active per token), consistent with our gpt-oss finding that scale reduces abandoned approaches. Between the April and August releases of V4 Pro, which share a model structure \citep{deepseek2026v4pro0813}, backtracking does not fall while the path to the answer shortens, mirroring the GLM finding that post-training condenses prose while search stays roughly the same. The path to the answer shortens with every release, from 11{,}700 to 4{,}000 tokens, consistent with terser writing; DeepSeek reports training V4 with length penalties \citep{deepseekai2026deepseekv4}.

Text after the answer behaves differently. It is mostly re-checking, it grows to 58\% of the trace in the August release, and it appears to track the effort setting: re-running the April release at maximal effort adds tokens mainly after the answer (Appendix~\ref{app:after_answer}). Total length therefore understates how much more directly these models reach an answer, though checking has partly moved after the answer rather than disappeared. Finally, the open-weight models remain far from the frontier: the path to the answer in V4 Pro is still 12$\times$ the MHD, while the full traces of GPT-6-Astra and Fable 5.1 average about 3$\times$. DeepSeek's gains thus have two sources: across model generations it abandons fewer approaches, as experts do, and with every release it writes a shorter path to the answer.

\section{Discussion}
\label{sec:discussion}

Nearly two years after reasoning models were introduced, they solve the same problems with a fraction of the tokens: frontier traces are now within a few multiples of the expert's written solution, and a small share are already shorter. For proprietary models, traces are hidden, so token counts alone cannot say whether this comes from less search or terser prose. The joint decline in mean and variance is consistent with less search, since in the GLM pair, post-training that compressed prose did not reduce variance. In open-weight models, we find evidence for both. Larger models search less, as the expertise literature predicts: they abandon fewer approaches. Post-training makes models write more tersely, shortening what is written without reducing search. Across DeepSeek releases, models abandon fewer approaches and reach the answer with fewer tokens. Checking, however, does not disappear: verification before the answer falls, but re-checking after the answer grows, and its amount appears to track the effort setting. We therefore read the frontier trend as models approaching expert-length solutions, not as proof that they reason as experts do. Further downward pressure on length, for example from additional reinforcement learning with length penalties, could push traces below what a human can follow.

Because inference is billed per token, tokens per problem solved are a direct cost to users. Two forces have compounded to make a given capability cheaper: the price per token has fallen roughly 5--10$\times$ per year through hardware and algorithmic gains \citep{gundlach2025price}, and, as we show,  tokens needed to solve a given problem have fallen roughly 3.4--6.6$\times$ per year. \citet{erol2025costofpass} define the cost-of-pass, the expected cost of a correct answer, and document its decline. Our work shows one channel through which the decline occurs: tokens per correct answer decaying. 

Finally, shorter traces may come at a cost for oversight. Chain of thought is the primary interface for inspecting a model's reasoning, and monitors are shown to perform better when chains of thought are longer \citep{guan2025monitorability}. Pressure to shorten reasoning traces, whether from length penalties or market pressure on token consumption, creates incentives to reason less visibly \citep{korbak2025fragile, baker2025monitoring}. Our data show that Fable 5.1 already emits zero thinking tokens on a quarter of correct attempts, writing the derivation in the answer block instead, and both Astra and Fable 5.1 produce traces shorter than the minimal human derivation on 3--5\% of correct attempts. Chain of thought monitoring is currently among the best tools for catching misaligned behaviors such as scheming and reward hacking. The efficiency gains we document mark real progress in capabilities and user cost, yet they may be a double-edged sword. 

\paragraph{Limitations}
\label{sec:limitations}
Reasoning models are two years old, so each family contributes 6--9 releases and the wild-cluster bootstrap intervals are correspondingly wide; adding problems would not narrow them, since the trend is identified across releases. We study competition mathematics with a replication in competition physics; gains may differ in domains without verifiable answers. We measure efficiency on a fixed set of problems that models across the series can solve. Within this set, tokens per correct trace also fall on the problems each model finds hardest (Appendix~\ref{app:limit}), but recent flagship models have few such problems, so the evidence is thinnest for the newest models. As models improve they are also given harder problems: on research-level questions, \citet{thompson2026ai} report reasoning tokens per question rising from o1 to GPT-5.4 and falling with GPT-5.5, under an agentic pipeline.

Our account of where the gains come from rests on open-weight models. The check that a model's core reasoning is of the MHD's length covers one model, and the decomposition covers only DeepSeek with an LLM judge. We cannot observe whether the same holds for proprietary models.

Finally, comparisons across releases rest on provider settings we cannot hold fixed. We evaluate at ``medium'' effort and estimate within family, but providers may re-tune what medium means; the trend appears at all three effort settings and across token budgets (Figure~\ref{fig:effort}). In the one case we can test (DeepSeek), the effort setting mainly changes the amount of text after the answer. Four of fifteen models have cutoffs after the competitions and may have seen the problems or their published solutions; the pre-cutoff estimates in Table~\ref{tab:decay} bound that effect.

\subsection*{AI use statement}

In this work, we used generative AI tools for producing figures and analysis via Claude Code and writing code to pass to the OpenAI/Anthropic APIs for running the problem set, which was verified by the authors. We used LLM judges to decompose reasoning traces. We also used AI for assistance in finding related literature which was verified by the authors. The framework and concepts were developed by the authors; AI was used for some drafting assistance and to polish and refine the text. 

\subsection*{Ethics statement}

We have no ethical considerations to state. 
\subsection*{Reproducibility statement}

All mathematics problems are drawn from the publicly available 2026 AIME I, AIME II, and February 2026 HMMT contests, and the physics problems from the 2026 F=ma, USAPhO, and IPhO papers (Appendix~\ref{app:physics}). The minimal human derivations are the shortest solutions posted on the Art of Problem Solving Wiki and HMMT website as of June 2026 and the physics websites as of November 2026, and Section~\ref{empirical} describes their selection and per-model tokenization. Section~\ref{empirical} and footnotes specify the evaluation protocol: model identifiers, reasoning-effort setting, the 40,000-token cap, the number of attempts per problem ($k = 8$ for the full problem set, $k = 32$ for the hard-but-doable subset), and grading by mathematical equivalence to the answer key. DeepSeek models were run through a single provider on OpenRouter with a 64{,}000-token cap (Appendix~\ref{app:deepseek}). The trace decomposition uses Claude Opus 4.8 as the judge and Gemini 2.5 Flash as the reader model, with prompts and settings in Appendix~\ref{app:traces}. The regression specification, sample restrictions, and wild-cluster-bootstrap procedure are given in Section~\ref{sec:forecast} and Table~\ref{tab:decay}; alternative MHD specifications and the pre-cutoff subsample are in Table~\ref{tab:floor_robustness}. The LLM-judge prompts used for the trace analysis and decomposition in Section~\ref{sec:casestudies} are in Appendix~\ref{app:judge}. The repository is here: \url{https://github.com/natalialanzoni/reasoning_alg_progress}. Because proprietary reasoning traces are not returned by either provider, the reported token counts are the completion-token counts from each provider's API at the time of collection; we note that provider-side changes may affect exact replication.


\subsubsection*{Acknowledgments}
We thank Tyler Li and Fabian Ruiz at MIT for excellent research assistance. We are grateful for thoughtful comments from Alex Fogelson, Hans Gundlach, Jie Ren and Jayson Lynch. MIT FutureTech provided funding and support.

\bibliography{iclr2027_conference}

@misc{aggarwal2025l1,
  title={L1: Controlling How Long A Reasoning Model Thinks With Reinforcement Learning},
  author={Aggarwal, Pranjal and Welleck, Sean},
  journal={arXiv preprint arXiv:2503.04697},
  year={2025}
}

@article{chen2024think,
  title={Do NOT Think That Much for 2+3=? On the Overthinking of o1-Like LLMs},
  author={Chen, Xingyu and Xu, Jiahao and Liang, Tian and He, Zhiwei and Pang, Jianhui and Yu, Dian and Song, Linfeng and Liu, Qiuzhi and Zhou, Mengfei and Zhang, Zhuosheng and Wang, Rui and Tu, Zhaopeng and Mi, Haitao and Yu, Dong},
  journal={arXiv preprint arXiv:2412.21187},
  year={2024}
}

@article{devries2023growing,
  title={The growing energy footprint of artificial intelligence},
  author={de Vries, Alex},
  journal={Joule},
  volume={7},
  number={10},
  pages={2191--2194},
  year={2023},
  publisher={Elsevier}
}

@misc{epoch2025outputlength,
  title={LLM responses to benchmark questions are getting longer over time},
  author={{Epoch AI}},
  year={2025},
  month={apr},
  howpublished={\url{https://epoch.ai/data-insights/output-length}}
}

@misc{guan2025monitorability,
  title        = {Evaluating Chain-of-Thought Monitorability},
  author       = {Guan, Melody Y. and others},
  year         = {2025},
  howpublished = {\url{https://openai.com/index/evaluating-chain-of-thought-monitorability/}},
  note         = {OpenAI}
}

@misc{korbak2025fragile,
  title        = {Chain of Thought Monitorability: A New and Fragile Opportunity for AI Safety},
  author       = {Korbak, Tomek and others},
  year         = {2025},
  howpublished = {\url{https://arxiv.org/abs/2507.11473}}
}

@inproceedings{luccioni2023power,
  title={Power Hungry Processing: Watts Driving the Cost of AI Deployment?},
  author={Luccioni, Alexandra Sasha and Jernite, Yacine and Strubell, Emma},
  booktitle={Proceedings of the 2024 ACM Conference on Fairness, Accountability, and Transparency},
  year={2023},
  note={arXiv preprint arXiv:2311.16863}
}

@misc{openai2026gpt52,
  title={Introducing GPT-5.2},
  author={{OpenAI}},
  year={2025},
  month={dec},
  howpublished={\url{https://openai.com/index/introducing-gpt-5-2/}}
}

@misc{snell2024scaling,
  title={Scaling LLM Test-Time Compute Optimally can be More Effective than Scaling Model Parameters},
  author={Snell, Charlie and Lee, Jaehoon and Xu, Kelvin and Kumar, Aviral},
  year={2024},
  eprint={2408.03314},
  archivePrefix={arXiv},
  primaryClass={cs.LG},
  url={https://arxiv.org/abs/2408.03314}
}

@article{sui2025stop,
  title={Stop Overthinking: A Survey on Efficient Reasoning for Large Language Models},
  author={Sui, Yang and Chuang, Yu-Neng and Wang, Guanchu and Zhang, Jiamu and Zhang, Tianyi and Yuan, Jiayi and Liu, Hongyi and Wen, Andrew and Zhong, Shaochen and Chen, Hanjie and Hu, Xia},
  journal={arXiv preprint arXiv:2503.16419},
  year={2025}
}

@article{arora2025training,
  title={Training Language Models to Reason Efficiently},
  author={Arora, Daman and Zanette, Andrea},
  journal={arXiv preprint arXiv:2502.04463},
  year={2025}
}

@article{han2025tale,
  title={Token-Budget-Aware LLM Reasoning},
  author={Han, Tingxu and Wang, Zhenting and Fang, Chunrong and Zhao, Shiyu and Ma, Shiqing and Chen, Zhenyu},
  journal={arXiv preprint arXiv:2412.18547},
  year={2025}
}

@article{zhang2025adaptthink,
  title={AdaptThink: Reasoning Models Can Learn When to Think},
  author={Zhang, Jiajie and others},
  journal={arXiv preprint arXiv:2505.13417},
  year={2025}
}

@article{hao2024coconut,
  title={Training Large Language Models to Reason in a Continuous Latent Space},
  author={Hao, Shibo and Sukhbaatar, Sainbayar and Su, DiJia and Li, Xian and Hu, Zhiting and Weston, Jason and Tian, Yuandong},
  journal={arXiv preprint arXiv:2412.06769},
  year={2024}
}

@article{du2025ockbench,
  title={OckBench: Measuring the Efficiency of LLM Reasoning},
  author={Du, Zheng and Kang, Hao and Han, Song and Krishna, Tushar and Zhu, Ligeng},
  journal={arXiv preprint arXiv:2511.05722},
  year={2025}
}

@article{reasonbench2025,
  title={ReasonBench: Benchmarking the (In)Stability of LLM Reasoning},
  journal={arXiv preprint arXiv:2512.07795},
  year={2025}
}

@article{gundlach2025price,
  title={The Price of Progress: Algorithmic Efficiency and the Falling Cost of AI Inference},
  author={Gundlach, Hans and Lynch, Jayson and Mertens, Matthias and Thompson, Neil},
  journal={arXiv preprint arXiv:2511.23455},
  year={2025}
}

@article{erol2025costofpass,
  title={Cost-of-Pass: An Economic Framework for Evaluating Language Models},
  author={Erol, Mehmet Hamza and El, Batu and Suzgun, Mirac and Yuksekgonul, Mert and Zou, James},
  journal={arXiv preprint arXiv:2504.13359},
  year={2025}
}

@article{baker2025monitoring,
  title={Monitoring Reasoning Models for Misbehavior and the Risks of Promoting Obfuscation},
  author={Baker, Bowen and Huizinga, Joost and Gao, Leo and Dou, Zehao and Guan, Melody Y. and Madry, Aleksander and Zaremba, Wojciech and Pachocki, Jakub and Farhi, David},
  journal={arXiv preprint arXiv:2503.11926},
  year={2025}
}

@misc{pu2025thoughtterminatorbenchmarkingcalibratingmitigating,
      title={THOUGHTTERMINATOR: Benchmarking, Calibrating, and Mitigating Overthinking in Reasoning Models}, 
      author={Xiao Pu and Michael Saxon and Wenyue Hua and William Yang Wang},
      year={2025},
      eprint={2504.13367},
      archivePrefix={arXiv},
      primaryClass={cs.CL},
      url={https://arxiv.org/abs/2504.13367}, 
}

@misc{gao2025faroptimalreasoningefficiency,
      title={How Far Are We from Optimal Reasoning Efficiency?}, 
      author={Jiaxuan Gao and Shu Yan and Qixin Tan and Lu Yang and Shusheng Xu and Wei Fu and Zhiyu Mei and Kaifeng Lyu and Yi Wu},
      year={2025},
      eprint={2506.07104},
      archivePrefix={arXiv},
      primaryClass={cs.CL},
      url={https://arxiv.org/abs/2506.07104}, 
}

@misc{su2025underthinkingoverthinkingempiricalstudy,
      title={Between Underthinking and Overthinking: An Empirical Study of Reasoning Length and correctness in LLMs}, 
      author={Jinyan Su and Jennifer Healey and Preslav Nakov and Claire Cardie},
      year={2025},
      eprint={2505.00127},
      archivePrefix={arXiv},
      primaryClass={cs.CL},
      url={https://arxiv.org/abs/2505.00127}, 
}

@article{deepseek2025r1,
  title   = {{DeepSeek-R1}: Incentivizing Reasoning Capability in {LLMs} via Reinforcement Learning},
  author  = {{DeepSeek-AI}},
  journal = {arXiv preprint arXiv:2501.12948},
  year    = {2025},
  note    = {Also published in \emph{Nature}, 2025}
}

@article{kimi2025k15,
  title   = {Kimi k1.5: Scaling Reinforcement Learning with {LLMs}},
  author  = {{Kimi Team}},
  journal = {arXiv preprint arXiv:2501.12599},
  year    = {2025}
}

@article{singhal2023long,
  title   = {A Long Way to Go: Investigating Length Correlations in {RLHF}},
  author  = {Singhal, Prasann and Goyal, Tanya and Xu, Jiacheng and Durrett, Greg},
  journal = {arXiv preprint arXiv:2310.03716},
  year    = {2023}
}

@inproceedings{wu2025more,
  title     = {When More Is Less: Understanding Chain-of-Thought Length in {LLMs}},
  author    = {Wu, Yuyang and Wang, Yifei and Ye, Ziyu and Du, Tianqi and Jegelka, Stefanie and Wang, Yisen},
  booktitle = {International Conference on Learning Representations},
  year      = {2026},
  note      = {arXiv:2502.07266}
}

@article{luo2025o1pruner,
  title   = {{O1-Pruner}: Length-Harmonizing Fine-Tuning for o1-Like Reasoning Pruning},
  author  = {Luo, Haotian and Shen, Li and He, Haiying and Wang, Yibo and Liu, Shiwei and Li, Wei and Tan, Naiqiang and Cao, Xiaochun and Tao, Dacheng},
  journal = {arXiv preprint arXiv:2501.12570},
  year    = {2025}
}

@article{hou2025thinkprune,
  title   = {{ThinkPrune}: Pruning Long Chain-of-Thought of {LLMs} via Reinforcement Learning},
  author  = {Hou, Bairu and Zhang, Yang and Ji, Jiabao and Liu, Yujian and Qian, Kaizhi and Andreas, Jacob and Chang, Shiyu},
  journal = {arXiv preprint arXiv:2504.01296},
  year    = {2025}
}

@article{muennighoff2025s1,
  title   = {s1: Simple Test-Time Scaling},
  author  = {Muennighoff, Niklas and Yang, Zitong and Shi, Weijia and Li, Xiang Lisa and Fei-Fei, Li and Hajishirzi, Hannaneh and Zettlemoyer, Luke and Liang, Percy and Cand{\`e}s, Emmanuel and Hashimoto, Tatsunori},
  journal = {arXiv preprint arXiv:2501.19393},
  year    = {2025}
}

@inproceedings{liu2025drgrpo,
  title     = {Understanding {R1-Zero}-Like Training: A Critical Perspective},
  author    = {Liu, Zichen and Chen, Changyu and Li, Wenjun and Qi, Penghui and Pang, Tianyu and Du, Chao and Lee, Wee Sun and Lin, Min},
  booktitle = {Conference on Language Modeling (COLM)},
  year      = {2025},
  note      = {arXiv:2503.20783}
}

@article{yu2025dapo,
  title   = {{DAPO}: An Open-Source {LLM} Reinforcement Learning System at Scale},
  author  = {Yu, Qiying and Zhang, Zheng and Zhu, Ruofei and others},
  journal = {arXiv preprint arXiv:2503.14476},
  year    = {2025}
}

@inproceedings{ho2024algorithmic,
  title     = {Algorithmic Progress in Language Models},
  author    = {Ho, Anson and Besiroglu, Tamay and Erdil, Ege and Owen, David and Rahman, Robi and Guo, Zifan Carl and Atkinson, David and Thompson, Neil and Sevilla, Jaime},
  booktitle = {Advances in Neural Information Processing Systems},
  volume    = {37},
  year      = {2024}
}

@misc{mertens2026secretsaucelargelanguage,
  title   = {Is There ``Secret Sauce'' in Large Language Model Development?},
  author  = {Mertens, Matthias and Fischl-Lanzoni, Natalia and Thompson, Neil},
  year    = {2026},
  eprint  = {2602.07238},
  archivePrefix = {arXiv},
  primaryClass  = {cs.AI},
  url     = {https://arxiv.org/abs/2602.07238}
}

@article{fortune2026uber,
  title   = {After Blowing Through {AI} Budget in a Matter of Months, {Uber} {CTO} Says Tokenmaxxing Era Is Over},
  author  = {{Fortune}},
  journal = {Fortune},
  year    = {2026},
  month   = {August},
  url     = {https://fortune.com/2026/08/07/uber-ai-spending-tokenmaxxing-is-over-cto/}
}

@book{newell1972human,
  title     = {Human Problem Solving},
  author    = {Newell, Allen and Simon, Herbert A.},
  publisher = {Prentice-Hall},
  address   = {Englewood Cliffs, NJ},
  year      = {1972}
}

@book{degroot1978thought,
  title     = {Thought and Choice in Chess},
  author    = {de Groot, Adriaan D.},
  publisher = {Mouton},
  address   = {The Hague},
  edition   = {2nd},
  year      = {1978},
  note      = {Original Dutch edition 1946; first English edition 1965}
}

@article{chase1973perception,
  title   = {Perception in Chess},
  author  = {Chase, William G. and Simon, Herbert A.},
  journal = {Cognitive Psychology},
  volume  = {4},
  number  = {1},
  pages   = {55--81},
  year    = {1973}
}

@article{larkin1980expert,
  title   = {Expert and Novice Performance in Solving Physics Problems},
  author  = {Larkin, Jill and McDermott, John and Simon, Dorothea P. and Simon, Herbert A.},
  journal = {Science},
  volume  = {208},
  number  = {4450},
  pages   = {1335--1342},
  year    = {1980}
}

@article{chi1981categorization,
  title   = {Categorization and Representation of Physics Problems by Experts and Novices},
  author  = {Chi, Michelene T. H. and Feltovich, Paul J. and Glaser, Robert},
  journal = {Cognitive Science},
  volume  = {5},
  number  = {2},
  pages   = {121--152},
  year    = {1981}
}

@inproceedings{nikankin2026reasoningmodelsknowwhats,
  title     = {Reasoning Models Know What's Important, and Encode It in Their Activations},
  author    = {Nikankin, Yaniv and Tutek, Martin and Ashuach, Tomer and Rosenfeld, Jonathan S. and Belinkov, Yonatan},
  booktitle = {Conference on Language Modeling (COLM)},
  year      = {2026},
  note      = {arXiv:2604.18307}
}

@article{gandhi2025cognitive,
  title   = {Cognitive Behaviors that Enable Self-Improving Reasoners, or, Four Habits of Highly Effective {STaRs}},
  author  = {Gandhi, Kanishk and Chakravarthy, Ayush and Singh, Anikait and Lile, Nathan and Goodman, Noah D.},
  journal = {arXiv preprint arXiv:2503.01307},
  year    = {2025}
}

@misc{openaioss,
  title        = {gpt-oss-120b \& gpt-oss-20b Model Card},
  author       = {{OpenAI}},
  howpublished = {arXiv preprint arXiv:2508.10925},
  month        = {August},
  year         = {2025}
}

@misc{zai2026glm53,
  title        = {{GLM-5.3}},
  author       = {{Z.ai}},
  howpublished = {\url{https://z.ai/blog/glm-5.3}},
  month        = {August},
  year         = {2026},
  note         = {Released 14 August 2026. ``It uses the same base model as GLM-5.2 --- every gain comes from post-training.''}
}

@article{efrati2026astra,
  title   = {{OpenAI} Technique in `{Astra}' Model Sparks Security Concerns},
  author  = {Efrati, Amir and Palazzolo, Stephanie and Drew, Rocket},
  journal = {The Information},
  year    = {2026},
  month   = {September},
  url     = {https://www.theinformation.com/articles/secret-technique-behind-openais-astra-model-sparks-security-concerns}
}

@article{thompson2026ai,
  title     = { AI Disruption and Falling Costs in Theory Research },
  author    = { Gabriel Manso and Claudio Mayrink Verdun and Neil Thompson },
  journal   = {  },
  year      = { 2026 },
  url       = { https://drive.google.com/file/d/1xpX-NsROKED7Pp3E5IwWIOehF7M2rx7y/view?usp=sharing }
}

@misc{deepseek2026v4pro0813,
  title        = {{DeepSeek-V4-Pro-0813} Model Card},
  author       = {{DeepSeek-AI}},
  year         = {2026},
  howpublished = {\url{https://huggingface.co/deepseek-ai/DeepSeek-V4-Pro-0813}},
  note         = {Accessed November 2026}
}

@misc{deepseekai2026deepseekv4,
  title         = {{DeepSeek-V4}: Towards Highly Efficient Million-Token Context Intelligence},
  author        = {{DeepSeek-AI}},
  year          = {2026},
  eprint        = {2606.19348},
  archivePrefix = {arXiv},
  note          = {arXiv:2606.19348}
}
\bibliographystyle{iclr2027_conference}

\setcounter{figure}{0}
\renewcommand{\thefigure}{A\arabic{figure}}
\setcounter{table}{0}
\renewcommand{\thetable}{A\arabic{table}}

\clearpage
\appendix

\section{Additional results on the trend}
\label{app:trend}

\begin{figure}[H]
    \centering
    \includegraphics[width=0.9\linewidth]{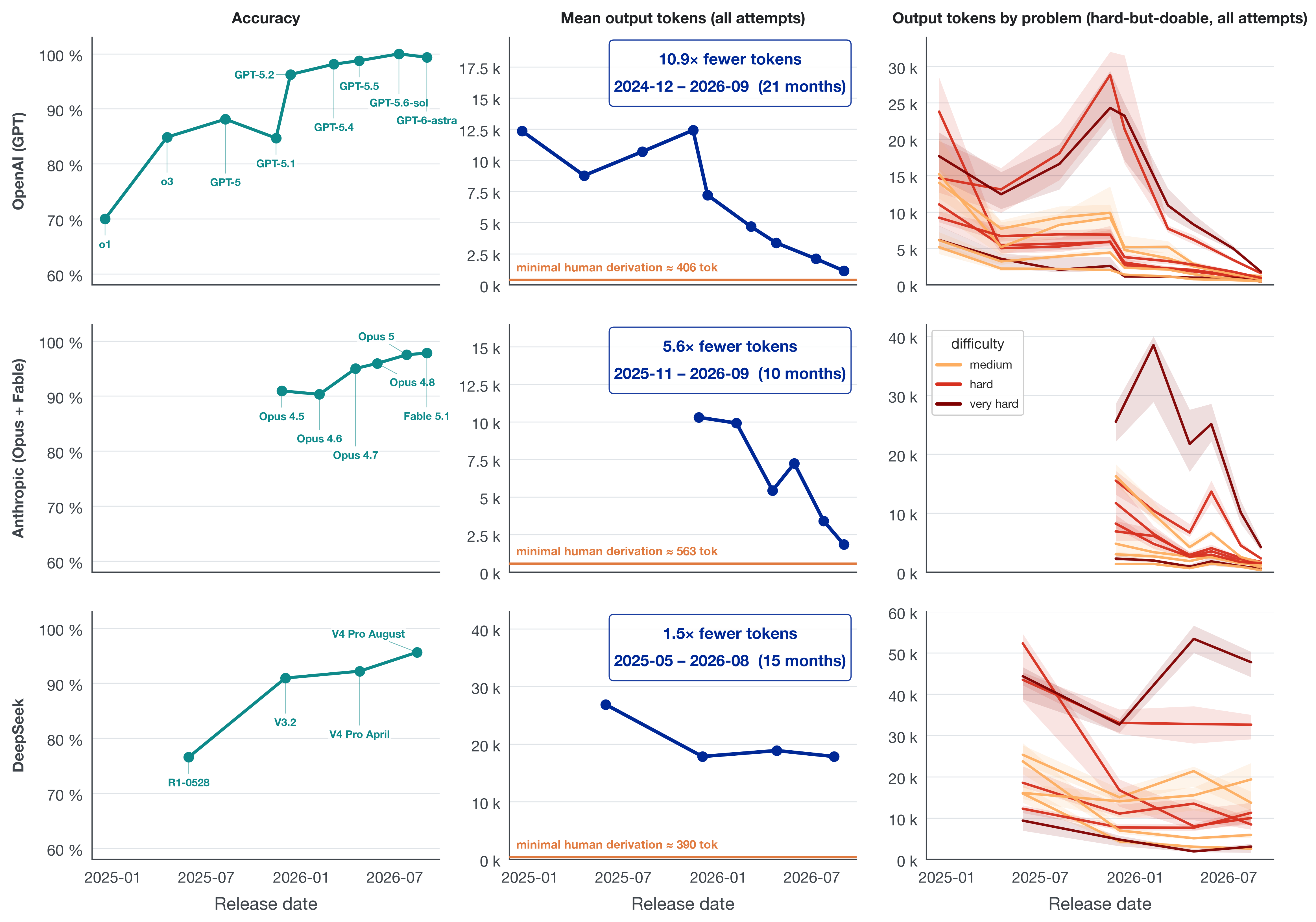}
    \caption{A replication of Figure~\ref{fig:fig1} but with all traces to account for selection on success. Conditioning on correct traces is conservative: repeating the analysis on all attempts including failures raises the compression from $8.5\times$ to $10.9\times$ for OpenAI, $4.8\times$ to $5.6\times$ for Anthropic and from $1.4\times$ to $1.5\times$ for DeepSeek.}
    \label{fig:app_fig2}
\end{figure}

\paragraph{All attempts}
Figure~\ref{fig:app_fig2} repeats the main figure on all attempts, correct or not, to account for selection on success.

\begin{figure}[H]
    \centering
    \includegraphics[width=0.9\linewidth]{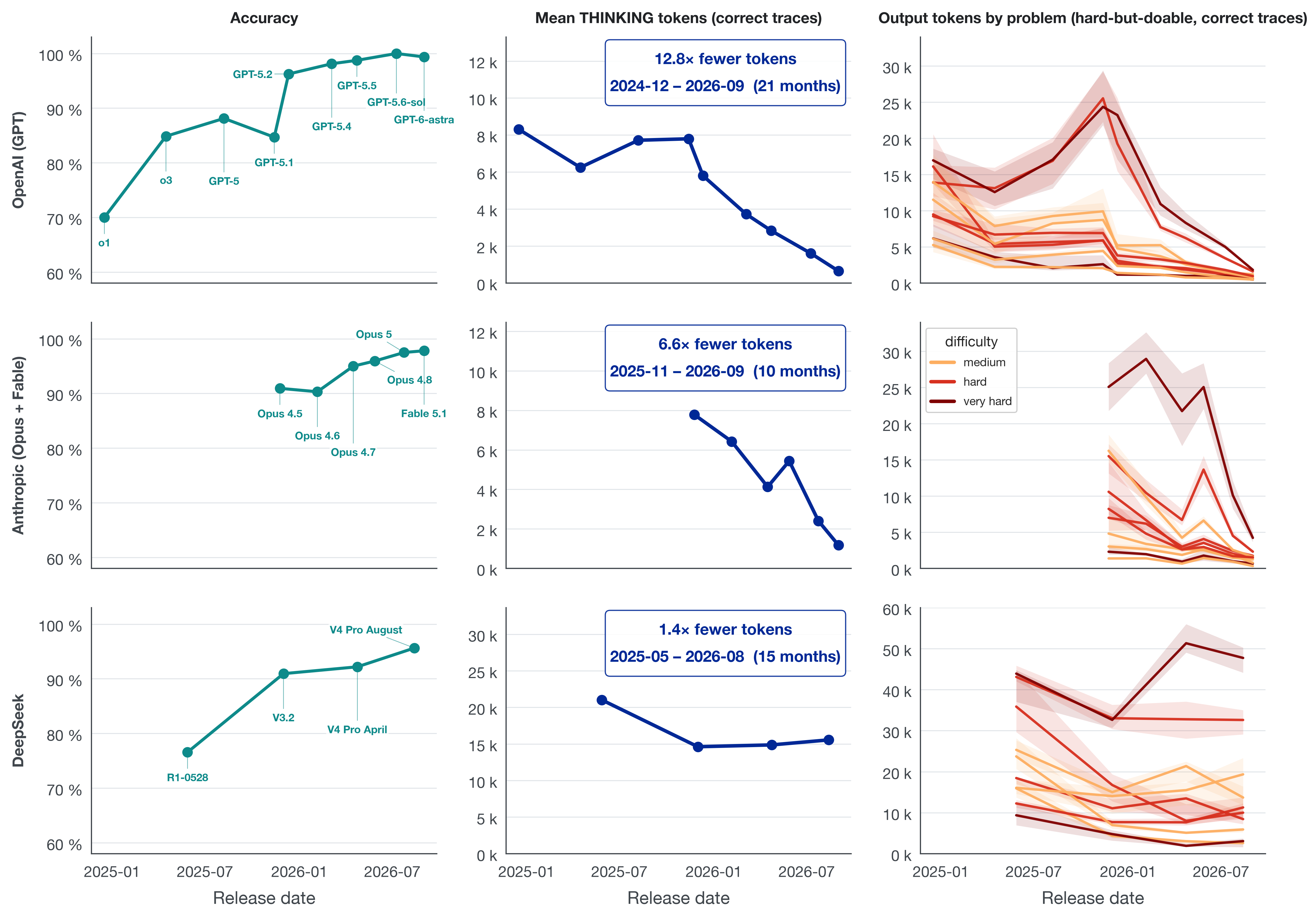}
    \caption{A replication of Figure~\ref{fig:fig1} but with only reasoning tokens to account for any formatting changes across model releases, such as switching to LaTeX. GPT-5.1 average token usage is flat from GPT-5 when looking at only reasoning tokens. We recalculate the decay rate with only reasoning tokens in Table~\ref{tab:floor_robustness}; the rate is similar, although this is partially mechanical and only illustrative as it subtracts no reference length.}
    \label{fig:app_only_reasoning}
\end{figure}

\paragraph{Reasoning tokens only}
Figure~\ref{fig:app_only_reasoning} repeats the main figure on reasoning tokens alone, which removes the effect of changes in answer formatting.

\paragraph{Variation across releases}
\label{variation_releases}
Within family, token usage does not fall monotonically. OpenAI's series rises from o3 to GPT-5 and again to GPT-5.1, which is also less accurate (84.7\% vs. 88.1\%). Part of the GPT-5.1 rise is formatting changes, as answers switch to LaTeX from that release onward.\footnote{We do not strip LaTeX, as users are billed for it. Re-estimating on reasoning tokens alone in Figure~\ref{fig:app_only_reasoning} and Table~\ref{tab:floor_robustness} addresses any formatting changes that may have occurred across model releases. GPT-5.1's token usage is flat from GPT-5 when examining reasoning tokens alone.} The GPT-5.2 generation is when OpenAI began advertising efficiency in its release notes \citep{openai2026gpt52}, consistent with earlier models having prioritized capability over efficiency. Claude Opus 4.8 is less efficient than its predecessor Opus 4.7, which may reflect an especially verbose model release.

\begin{figure}[H]
    \centering
    \includegraphics[width=0.9\linewidth]{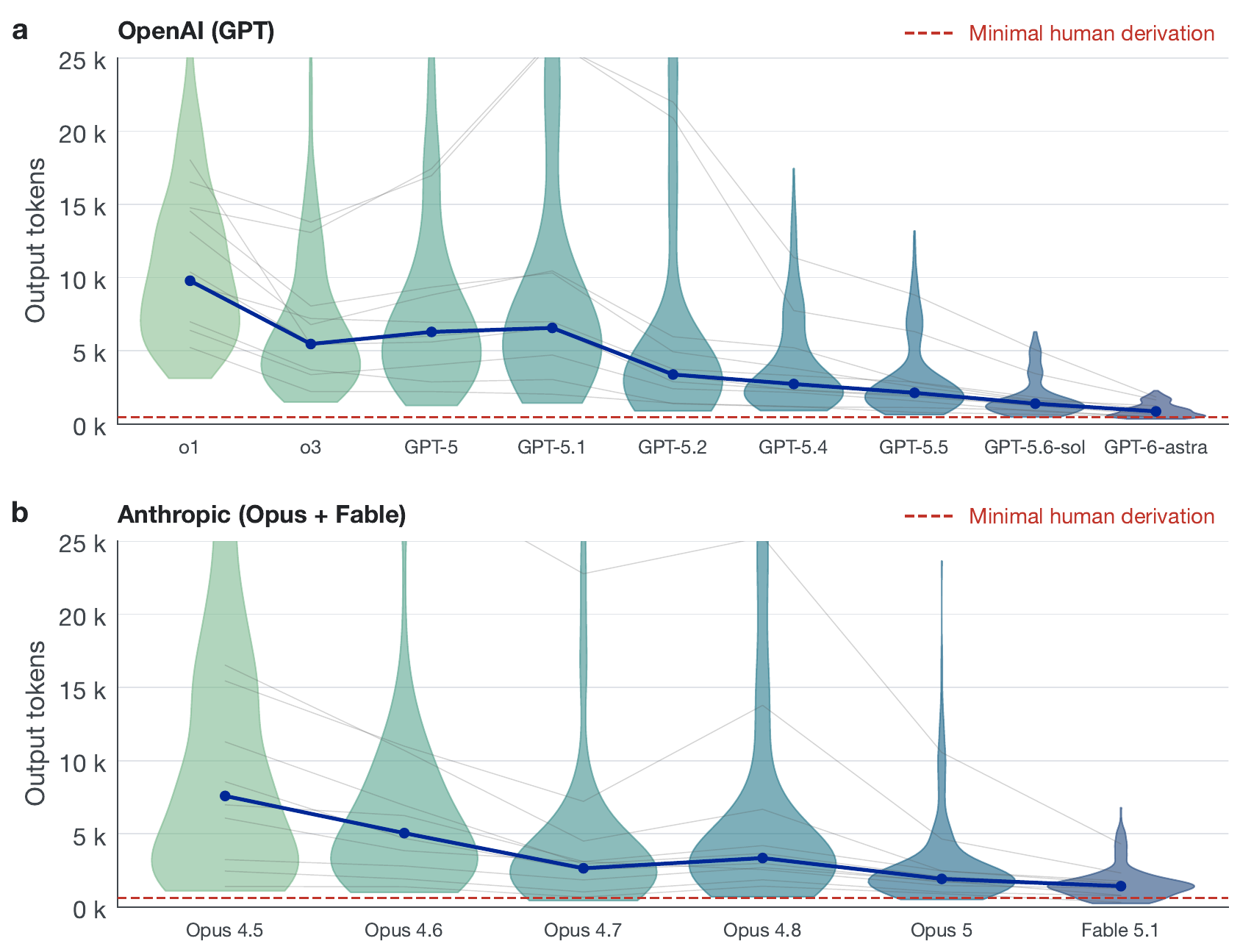}
    \caption{Hard-but-doable problem distributions. Tokens over time collapse towards the minimal human derivation both in terms of the mean tokens outputted per problem and the variance of attempts within problem.}
    \label{fig:hardbutdoable}
\end{figure}

\begin{figure}[H]
    \centering
    \includegraphics[width=\linewidth]{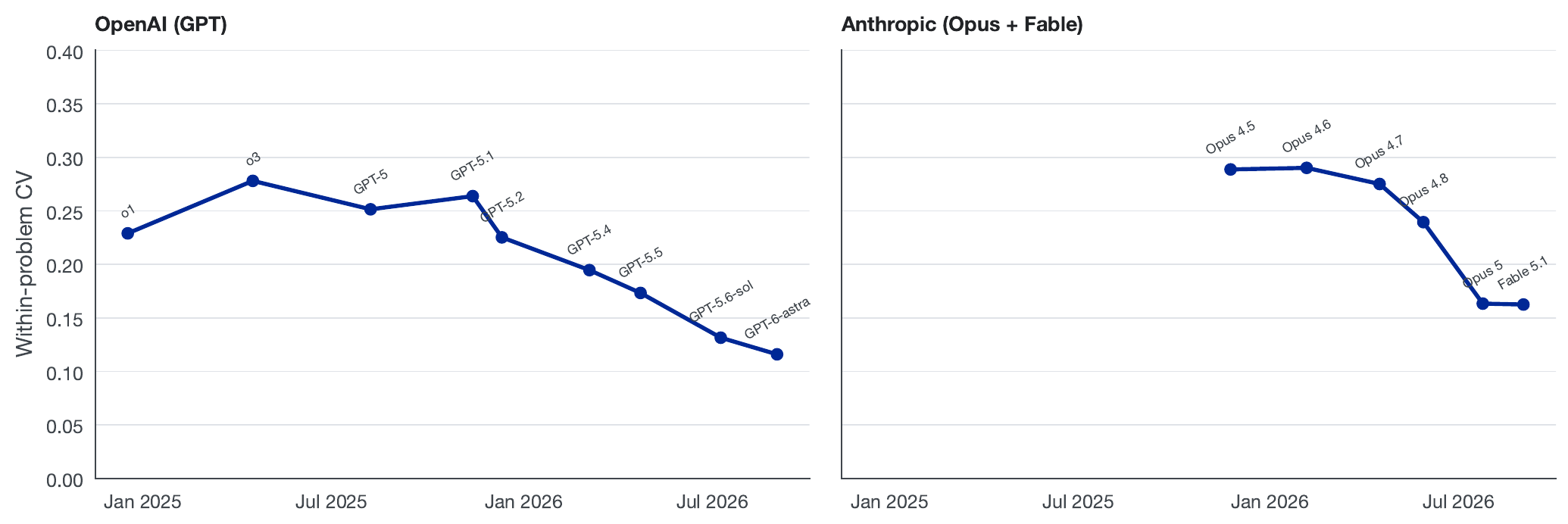}
    \caption{Variation across attempts falls faster than trace length. The coefficient of variation (standard deviation divided by mean) of output tokens across repeated correct attempts of the same problem, for OpenAI and Anthropic releases. It falls across releases in both families, so the decline in within-problem variance is not only a consequence of shorter traces.}
    \label{fig:cv}
\end{figure}

\paragraph{Within-problem distributions}
Figure~\ref{fig:hardbutdoable} shows the distribution of attempts on the hard-but-doable problems for each release, and Figure~\ref{fig:cv} shows the coefficient of variation across attempts.

\begin{figure}[H]
    \centering
    \includegraphics[width=0.9\linewidth]{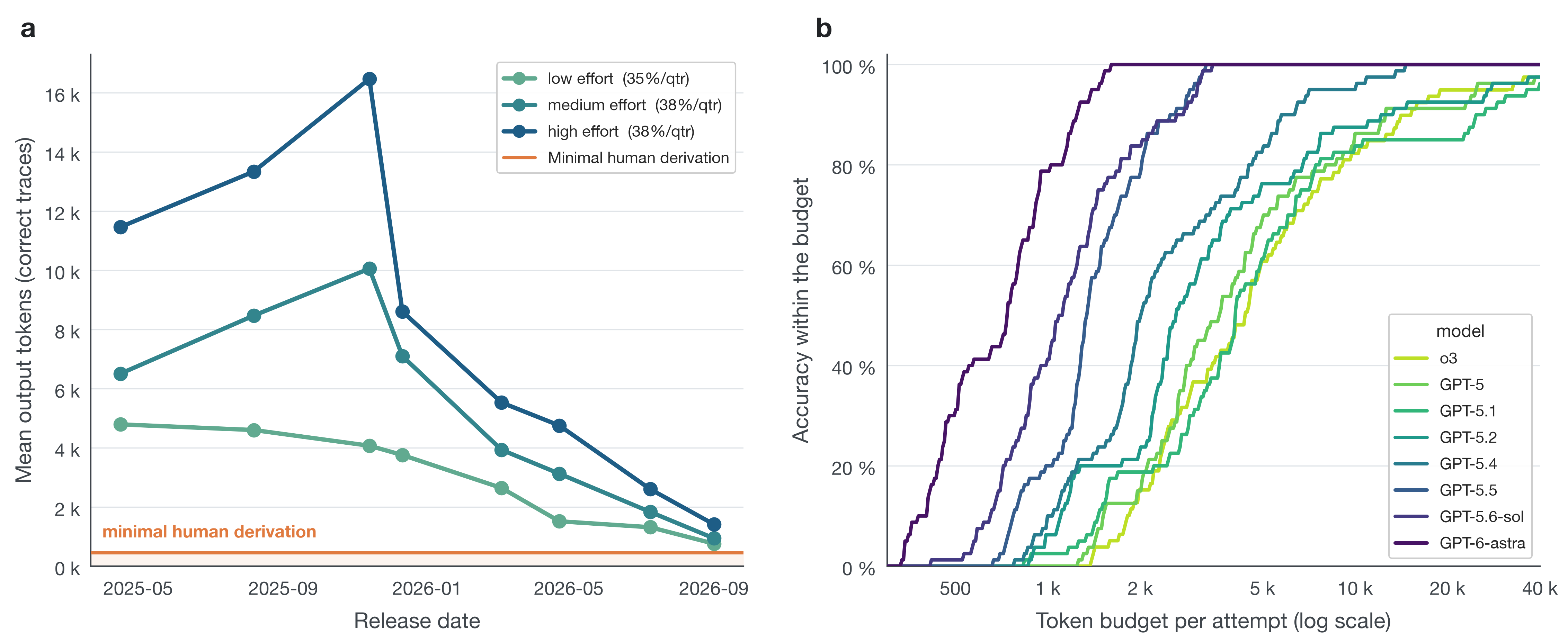}
    \caption{\textbf{Left:} Decay rate is robust across reasoning effort settings. We use the hard-but-doable sample of problems rather than our full problem set at $k=8$ attempts for the OpenAI series (a smaller sample of problems than our main text, so the decay rate is slightly different), and find similar decay rates across low, medium and high effort settings. \textbf{Right:} Efficiency holds across provider effort settings. Accuracy within a fixed token budget, for each model's best effort setting at each budget. An attempt counts if it is correct and finishes within the budget; longer attempts are scored as failures. Each generation reaches a given accuracy with fewer tokens than the last: GPT-6-Astra is more accurate at 2,000 tokens (100\%) than o3 at 20,000 (95\%). o1 was deprecated from the OpenAI API, so it is excluded on the right.}
    \label{fig:effort}
\end{figure}

\paragraph{Effort settings}
Figure~\ref{fig:effort} shows that the trend holds at each reasoning-effort setting and at matched token budgets.

\paragraph{Anthropic serving details} \label{app:serving} Adaptive thinking at medium effort was enabled for all Anthropic models except Opus~4.5, which predates adaptive thinking. Opus~4.5 was run with extended thinking at medium effort, with the thinking budget set just under the 40,000-token output cap.

\begin{figure}[H]
    \centering
    \includegraphics[width=\linewidth]{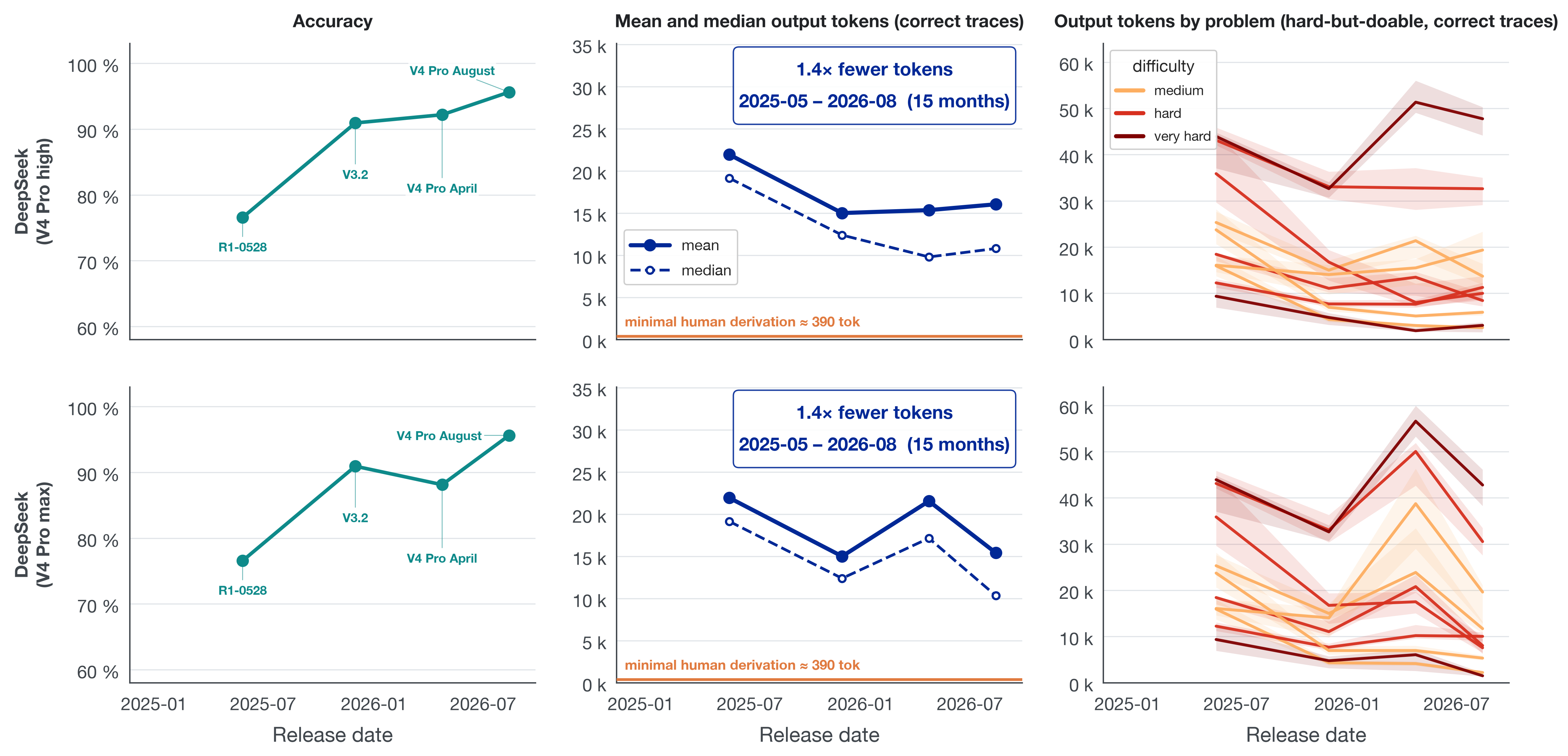}
    \caption{DeepSeek replication at maximum effort for V4 Pro April and August. R1 and V3.2 do not have effort settings. Accuracy is lower than at high effort because more traces hit the 64{,}000-token cap. The efficiency trend holds across effort settings for DeepSeek.}
    \label{fig:deepseek_max}
\end{figure}

\paragraph{DeepSeek evaluation details}
\label{app:deepseek}
For the DeepSeek series, we route all requests through a single provider on OpenRouter to keep serving conditions consistent. Because DeepSeek traces are longer, we raise the token cap to 64{,}000 so that correct solutions are not truncated. R1 and V3.2 have no effort setting; we run V4 Pro at high effort. Figure~\ref{fig:deepseek_max} repeats the analysis with V4 Pro at maximum effort.

\FloatBarrier

\section{A second domain: competition physics}
\label{app:physics}

To test whether the trend is specific to competition mathematics, we repeat the main analysis on 15 olympiad-level physics problems: five from the 2026 F=ma exam, seven from USAPhO, and three from the IPhO theory papers. We use items with verifiable answers and we remove the answer options from F=ma items so that all are free response. The MHD is each problem's official solution (we exclude problems with diagrams in the solutions); physics contests publish one solution per problem, so it is not the shortest of several. The protocol matches the main text: eight attempts per item at medium effort with a 40{,}000-token cap, for eight OpenAI models (o3 to GPT-6-Astra) and six Anthropic models. The contests were held on February 12 (F=ma), April 10 (USAPhO), and July 4--12 (IPhO), 2026. GPT-5.6-sol, GPT-6-Astra, Opus 5, and Fable 5.1 have training cutoffs in or after the month of F=ma, and GPT-6-Astra, Opus 5, and Fable 5.1 in or after the month of USAPhO. No model's cutoff reaches IPhO and the remaining ten models cannot have seen any of the problems.

\begin{figure}[H]
    \centering
    \includegraphics[width=\linewidth]{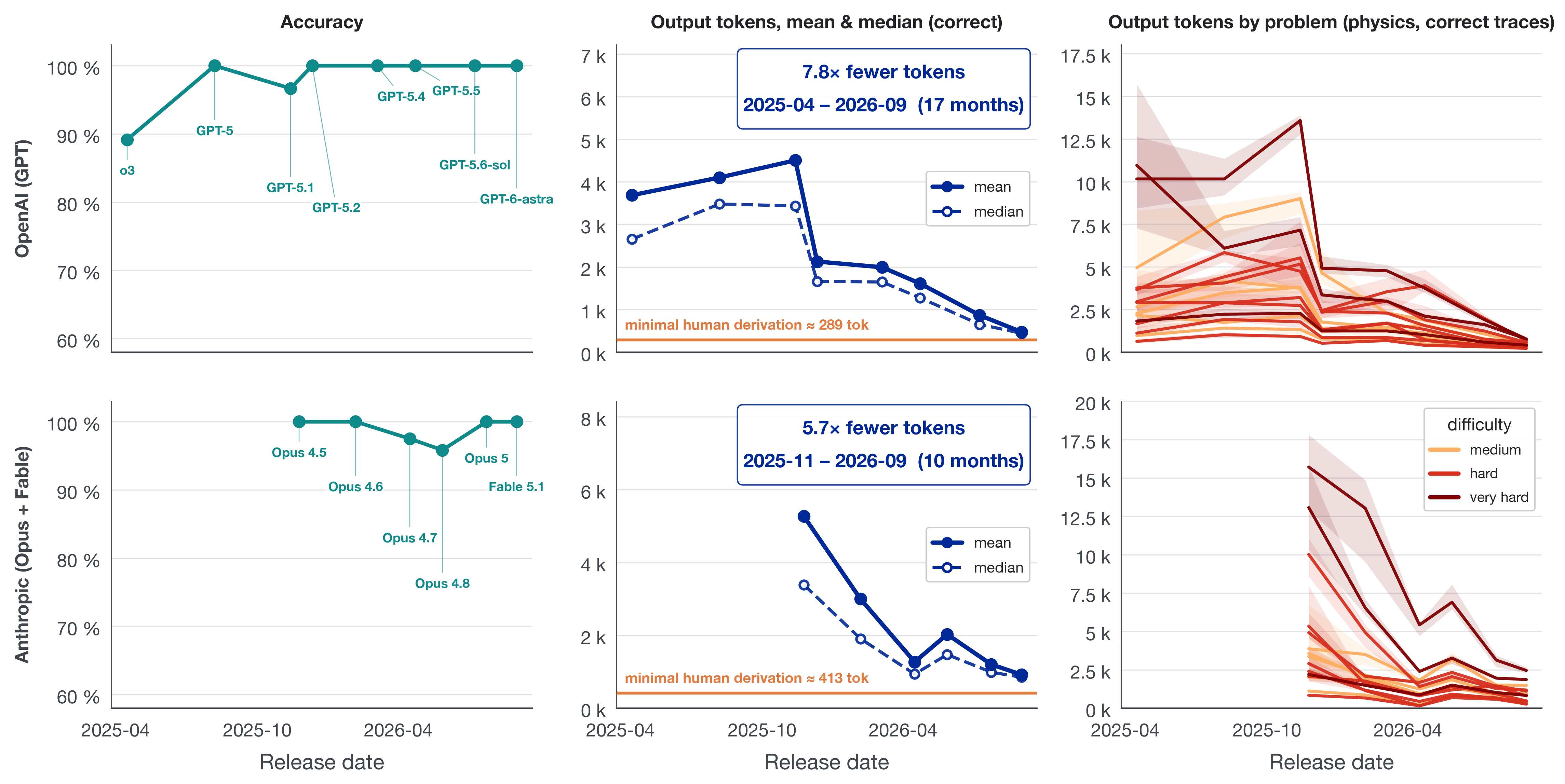}
    \caption{Reasoning-trace length on physics, in the format of Figure~\ref{fig:fig1}. Fifteen free-response items from the 2026 F=ma (5), USAPhO (7), and IPhO theory (3) papers, each attempted 8 times at medium effort with a 40k-token cap, for eight OpenAI models (top) and six Anthropic models (bottom). Left: accuracy. Center: mean (solid) and median (dashed) output tokens of correct traces, with the MHD (averaging 289 tokens for OpenAI; 413 for the latest Anthropic tokenizer). Right: each item's median and interquartile range over correct traces, colored by difficulty. F=ma problems are medium, USAPhO are hard, and IPhO are very hard. Mean length falls $7.8\times$ for OpenAI over 17 months and $5.7\times$ for Anthropic (5,268 to 918 tokens) over 10 months. o1 is absent because it was retired before the set was assembled.}
    \label{fig:physics_grid}
\end{figure}

\begin{figure}[H]
    \centering
    \includegraphics[width=\linewidth]{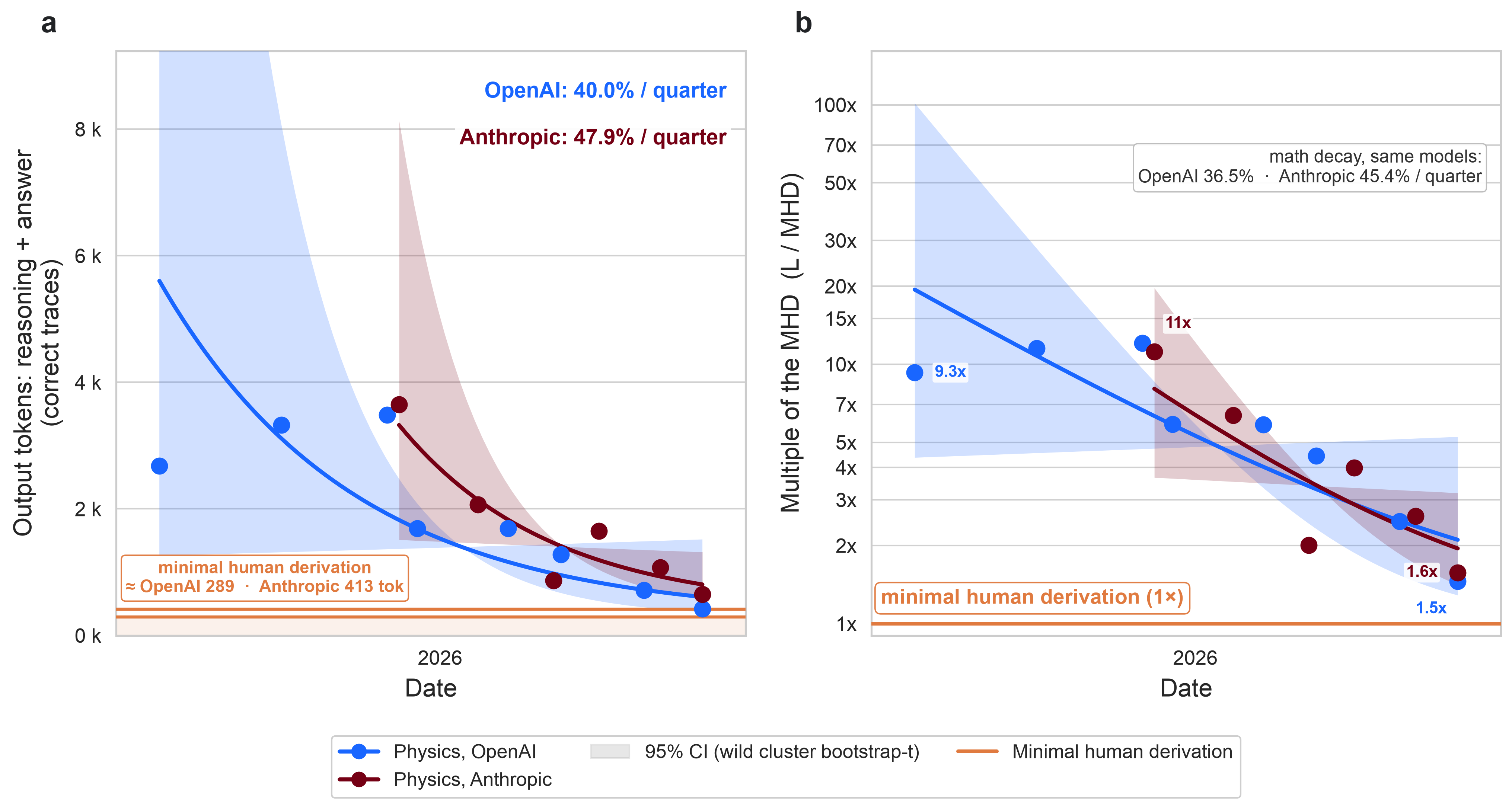}
    \caption{Decline of excess length on physics, in the format of Figure~\ref{fig:fig4_forecast}. (a) Output tokens of correct traces by model release date, with the fit $\log(L - \mathrm{MHD}_j) = \alpha_j + \beta m_i$. (b) The same fit as a multiple of the MHD. Shaded bands are 95\% intervals from the wild cluster bootstrap-t on the slope (Webb weights)}
    \label{fig:physics_decay}
\end{figure}

Accuracy is at or near 100\% for most models, and tokens per correct solution fall in both families (Figure~\ref{fig:physics_grid}), with the same release-to-release pattern as in mathematics: a sharp drop at GPT-5.2 and a rise at Opus 4.8. Excess length falls at 40.0\% per quarter for OpenAI and 47.9\% for Anthropic, close to the 36.5\% and 45.4\% estimated for the same models on the mathematics problems (Figure~\ref{fig:physics_decay}). With 15 items we treat this as evidence that the trend is not specific to one domain, not as a separate estimate of its rate.

\FloatBarrier
\clearpage
\section{Regression robustness}
\label{app:regression}

\paragraph{Leave-one-model-out}
Table~\ref{tab:leaveoneout} refits Eq.~\ref{eq:decay} dropping one model at a time.

\begin{table}[H]
    \centering
\begin{tabular}{lccc}
\toprule
Model left out & $\hat\beta$ (SE) & Quarterly & Observations \\
 & & reduction & \\
\midrule
\multicolumn{4}{l}{\textit{OpenAI (GPT)} (9 models; 8 per refit)} \\
\addlinespace[2pt]
None (all models) & $-0.132$ $(0.025)$ & $32.6\%$ & $2{,}610$ \\
\addlinespace[2pt]
o1 & $-0.152$ $(0.035)$ & $36.5\%$ & $2{,}386$ \\
o3 & $-0.145$ $(0.031)$ & $35.3\%$ & $2{,}343$ \\
GPT-5 & $-0.129$ $(0.025)$ & $32.1\%$ & $2{,}328$ \\
GPT-5.1 & $-0.129$ $(0.021)$ & $32.1\%$ & $2{,}339$ \\
GPT-5.2 & $-0.131$ $(0.023)$ & $32.4\%$ & $2{,}302$ \\
GPT-5.4 & $-0.134$ $(0.024)$ & $33.0\%$ & $2{,}296$ \\
GPT-5.5 & $-0.134$ $(0.025)$ & $33.2\%$ & $2{,}294$ \\
GPT-5.6-sol & $-0.130$ $(0.030)$ & $32.3\%$ & $2{,}290$ \\
GPT-6-Astra & $-0.104$ $(0.017)$ & $26.8\%$ & $2{,}302$ \\
\midrule
\multicolumn{4}{l}{\textit{Anthropic (Opus + Fable)} (6 models; 5 per refit)} \\
\addlinespace[2pt]
None (all models) & $-0.202$ $(0.035)$ & $45.4\%$ & $1{,}793$ \\
\addlinespace[2pt]
Opus 4.5 & $-0.237$ $(0.042)$ & $50.9\%$ & $1{,}503$ \\
Opus 4.6 & $-0.195$ $(0.033)$ & $44.4\%$ & $1{,}504$ \\
Opus 4.7 & $-0.203$ $(0.038)$ & $45.6\%$ & $1{,}497$ \\
Opus 4.8 & $-0.213$ $(0.028)$ & $47.2\%$ & $1{,}486$ \\
Opus 5 & $-0.215$ $(0.040)$ & $47.5\%$ & $1{,}481$ \\
Fable 5.1 & $-0.150$ $(0.021)$ & $36.3\%$ & $1{,}494$ \\
\bottomrule
\end{tabular}

    \caption{Leave-one-model-out refits of the decay regression (Eq.~\ref{eq:decay}). Each row drops one model and refits on the same 40 problems, dependent variable and wild-cluster bootstrap; ``None'' is the headline fit. The slope stays negative in every refit. The most influential models are each family's endpoints: dropping the newest model (GPT-6-Astra, Fable 5.1) lowers the quarterly reduction to 26.8\% and 36.3\%, and dropping the oldest (o1, Opus 4.5) raises it to 36.5\% and 50.9\%. Removing a model removes a cluster (8 per OpenAI refit, 5 per Anthropic refit); the question is whether any one model moves the slope, not whether each refit is separately significant.}
    \label{tab:leaveoneout}
\end{table}

\begin{figure}[H]
    \centering
    \includegraphics[width=0.9\linewidth]{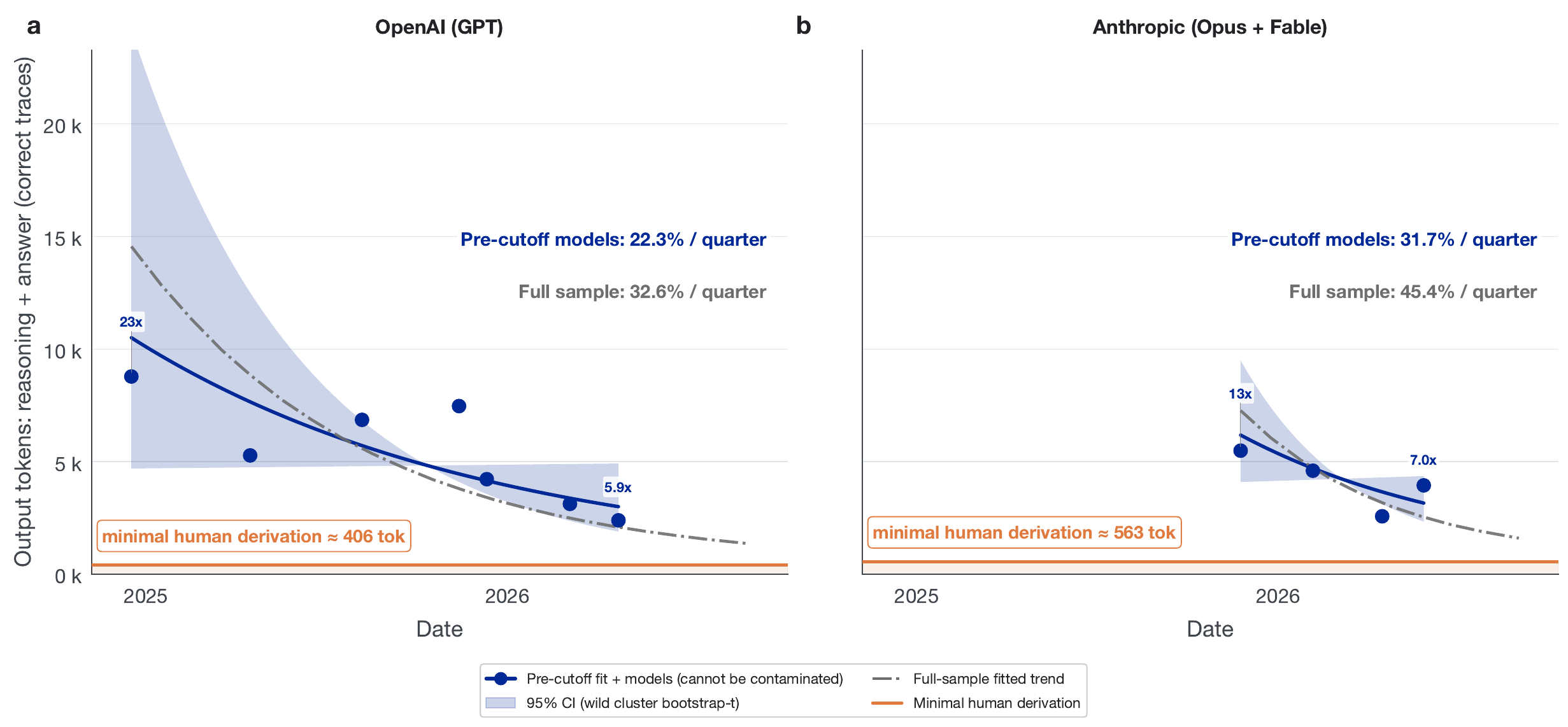}
    \caption{To address problem set contamination concerns, we refit our model with only models with training cutoff dates prior to our problem set release date in February 2026. The decay rate decreases, from 32.6\% to 22.3\% for OpenAI and from 45.4\% to 31.7\% for Anthropic. The sample comprises seven OpenAI and four Anthropic models. The lower rates partly reflect that pre-2026 OpenAI releases did not prioritize efficiency; GPT-5.1's slight rise is in part due to a switch to LaTeX-formatted answers (Figure~\ref{fig:app_only_reasoning}).}
    \label{fig:precutoff}
\end{figure}

\paragraph{Models trained before the competitions}
Figure~\ref{fig:precutoff} refits the regression on the models whose training cutoffs predate the problems.

\paragraph{Alternative reference lengths}
Table~\ref{tab:floor_robustness} replaces the shortest human solution with the median or mean published solution, and reports a fit on reasoning tokens only.

\begin{table}[H]
\centering
\small
\setlength{\tabcolsep}{4pt}
\begin{tabular}{llcccc}
\toprule
Family & Reference $\mathrm{MHD}_j$ & $\overline{\mathrm{MHD}}_j$ & $\hat\beta$ & Quarterly & Half-life \\
 & & (tok) & (SE) & reduction & (months) \\
\midrule
OpenAI (GPT) & shortest & 406 & $-0.132$ (0.025) & 32.6\% & 5.3 \\
 & median & 526 & $-0.140$ (0.026) & 34.4\% & 4.9 \\
 & mean & 541 & $-0.142$ (0.026) & 34.7\% & 4.9 \\
\addlinespace
 & thinking only & --- & $-0.134$ (0.023) & 33.1\% & 5.2 \\
\midrule
Anthropic (Opus + Fable) & shortest & 563 & $-0.202$ (0.035) & 45.4\% & 3.4 \\
 & median & 731 & $-0.220$ (0.036) & 48.2\% & 3.2 \\
 & mean & 748 & $-0.217$ (0.035) & 47.9\% & 3.2 \\
\addlinespace
 & thinking only & --- & $-0.182$ (0.016) & 42.1\% & 3.8 \\
\bottomrule
\end{tabular}

\vspace{3pt}
\caption{Alternative reference lengths in Eq.~\ref{eq:decay}, estimated per family on correct attempts over the 40 competition problems with problem fixed effects, wild cluster SE over the models in parentheses. ``Shortest'' is the specification in the main text. The mean and median rows replace $\mathrm{MHD}_j$ with the mean and median published solution; estimated rates move by about three percentage points. The thinking-only rows fit $\log L$ on reasoning tokens alone, excluding answer tokens, to control for formatting changes across releases (Figure~\ref{fig:app_only_reasoning}). The thinking-only rates of $33.1\%$ (OpenAI) and $42.1\%$ (Anthropic) indicate that reasoning tokens decline at a similar rate as total output.}
\label{tab:floor_robustness}
\end{table}

\paragraph{Alternative functional forms}
Table~\ref{tab:functional_forms} compares the exponential form used in the main text with two alternatives. A linear decline in tokens also fits, but it removes a fixed number of tokens each month so it predicts traces shorter than the MHD within about two months of the newest release and negative lengths soon after. The latest models instead level off as they approach the MHD, which a proportional decline describes better. Adding a quadratic term in release month shows that OpenAI's decline accelerates ($p = 0.020$), reflecting a flat period from o1 to GPT-5.1 followed by a faster decline; Anthropic's shows no significant change in rate ($p = 0.40$). We choose the exponential form in the main text because it fits both families without predicting impossible lengths, and we treat it as a description of the decline so far.

\begin{table}[H]
    \centering
    \small
\begin{tabular}{llcccc}
\toprule
 & & \multicolumn{2}{c}{OpenAI} & \multicolumn{2}{c}{Anthropic} \\
\cmidrule{3-4}\cmidrule{5-6}
Specification & Coefficient on & Estimate (SE) & $p$ & Estimate (SE) & $p$ \\
\midrule
Exponential: $\log(L-\mathrm{MHD})$ & Month & $-0.132$ (0.025) & 0.025 & $-0.202$ (0.035) & 0.068 \\
Changing rate: $\log(L-\mathrm{MHD})$ & Month$^2$ & $-0.0095$ (0.0020) & 0.020 & $-0.0198$ (0.0132) & 0.397 \\
Linear: $L-\mathrm{MHD}$ (tokens) & Month & $-480$ (60) & 0.007 & $-819$ (45) & 0.025 \\
\bottomrule
\end{tabular}
    \caption{The decline under other functional forms. Each row is a separate regression on the sample of Table~\ref{tab:decay} (correct traces above the MHD, 40 problems), with problem fixed effects. \emph{Exponential} is Eq.~\ref{eq:decay} and repeats Table~\ref{tab:decay}. \emph{Changing rate} adds the square of release month; a negative coefficient means the decline accelerates. \emph{Linear} regresses excess length, $L - \mathrm{MHD}$, on release month, so its coefficient is in tokens per month. Standard errors are from a wild cluster bootstrap over models; $p$-values are from a wild cluster bootstrap-$t$ with Webb weights (9 OpenAI and 6 Anthropic models).}
    \label{tab:functional_forms}
\end{table}

\begin{table}[H]
\centering
\small
\begin{tabular}{lllcccc}
\toprule
Specification & Family & Sample & $\hat\beta$ (SE) & $p$ & Quarterly & Half-life \\
 & & & & & reduction & (months) \\
\midrule
$\log(L/\mathrm{MHD})$, problem FE & OpenAI & all & $-0.107$ (0.017) & 0.019 & 27.6\% & 6.4 \\
 & OpenAI & pre-cutoff & $-0.075$ (0.012) & 0.052 & 20.1\% & 9.2 \\
 & Anthropic & all & $-0.176$ (0.017) & 0.052 & 41.1\% & 3.9 \\
 & Anthropic & pre-cutoff & $-0.144$ (0.040) & 0.065 & 35.2\% & 4.8 \\
\addlinespace
$\log(L/\mathrm{MHD})$, no FE & OpenAI & all & $-0.102$ (0.018) & 0.024 & 26.3\% & 6.8 \\
 & OpenAI & pre-cutoff & $-0.067$ (0.012) & 0.066 & 18.1\% & 10.4 \\
 & Anthropic & all & $-0.169$ (0.019) & 0.056 & 39.7\% & 4.1 \\
 & Anthropic & pre-cutoff & $-0.132$ (0.038) & 0.072 & 32.7\% & 5.3 \\
\bottomrule
\end{tabular}

\caption{Specifications that impose no lower limit on trace length. Wild-cluster-bootstrap standard errors (clustered by model) in parentheses; bootstrap-$t$ $p$-values.}
\label{tab:alt-spec}
\end{table}



\FloatBarrier

\section{Open-weight trace analyses}
\label{app:traces}

\begin{figure}[H]
    \centering
    \includegraphics[width=0.8\linewidth]{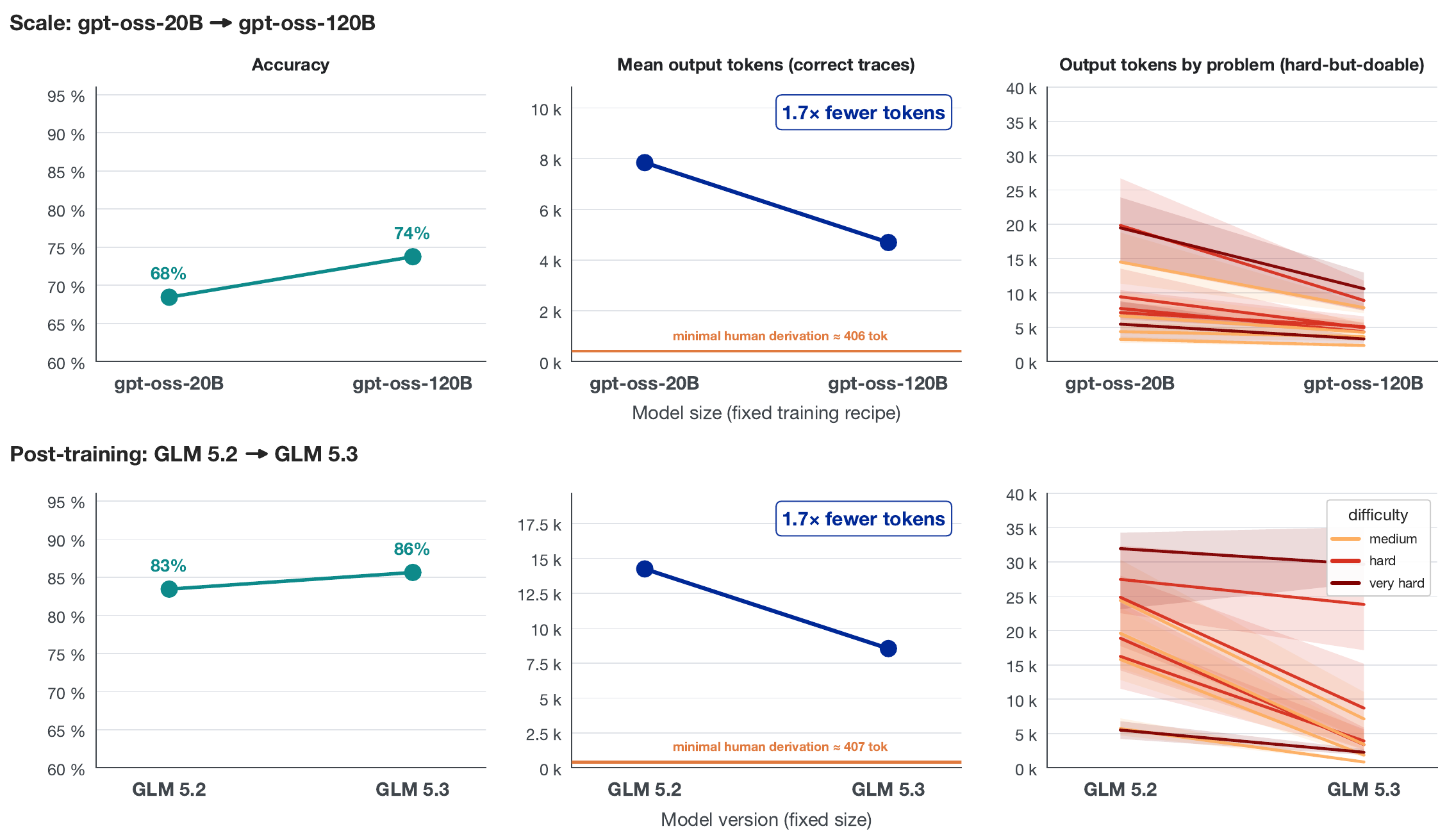}
    \caption{Where do efficiency gains come from: scale or post-training? \textbf{Top:} scale, gpt-oss-20B$\to$120B at a fixed training recipe. \textbf{Bottom:} post-training, GLM-5.2$\to$5.3 on a shared base model. Columns follow Figure~\ref{fig:fig1}: accuracy, mean output tokens over correct traces with the MHD ($k=8$, 40 problems), and per-problem median and IQR on the hard-but-doable subset ($k=32$), shaded by difficulty. Vertical scales differ between rows and are not comparable: gpt-oss was run at medium effort and GLM at high.}
    \label{fig:mechanism}
\end{figure}

\paragraph{Scale and post-training pairs}
Figure~\ref{fig:mechanism} shows the two matched pairs in the format of the main figure.

\paragraph{GLM 5.3 recall attempts}
\label{app:glm_recall}
Before any computation, GLM 5.3 attempts to recall an answer on 30\% of its traces and states a remembered answer on 18\%; none of these remembered answers are correct, and it cites contests from 1984--2025, never the 2026 contests the problems come from. In every case it then derives the answer, and the derivation, not the recalled answer, is what it reports. Recall therefore does not explain GLM 5.3's efficiency: the recalled answer never replaces the derivation. The other three models attempt recall on 1\% or fewer of traces and never state a remembered answer. It appears to have learned to attempt recall before derivation through its extensive post-training.

\paragraph{Judges for verification and backtracking counts}
\label{app:judge}
We use a lighter judge for verification (Gemini-2.5-Flash), a simpler detection task following the prompt of \citet{gandhi2025cognitive}, and a stronger judge for backtracking (Gemini-3.1-Pro), which requires tracking an approach across the trace until it is abandoned. We hand-checked 20 traces per behavior (5 per model). For backtracking (Gemini-3.1-Pro), judge counts were typically within 1--2 of manual counts, with errors uncorrelated with model identity. For verification (Gemini-2.5-Flash), the judge matched manual counts on 12 of 20 traces and overcounted by 2--3$\times$ on the remainder, mainly by splitting a single checking episode into multiple counts. Across all flagged verification steps, 65\% (199/304) were distinct real checks (60\% on gpt-oss-20B, 44\% on gpt-oss-120B, 76\% on GLM 5.2, and 89\% on GLM 5.3). Accounting for these error rates leaves every relative comparison in Table~\ref{tab:behaviors} in the same direction.

Both judges were run on every correct trace. On 15 traces, the verification judge exceeded its 65,535-token output limit before returning a count; the backtracking judge scored every trace. We drop these 15 traces from both behaviors so that verification and backtracking are measured on the same set. The dropped traces are among the longest, and computing backtracking on all correct traces instead changes the between-model backtracking ratios in Table~\ref{tab:behaviors} by at most 0.03.

\begin{figure}[H]
    \centering
    \includegraphics[width=\linewidth]{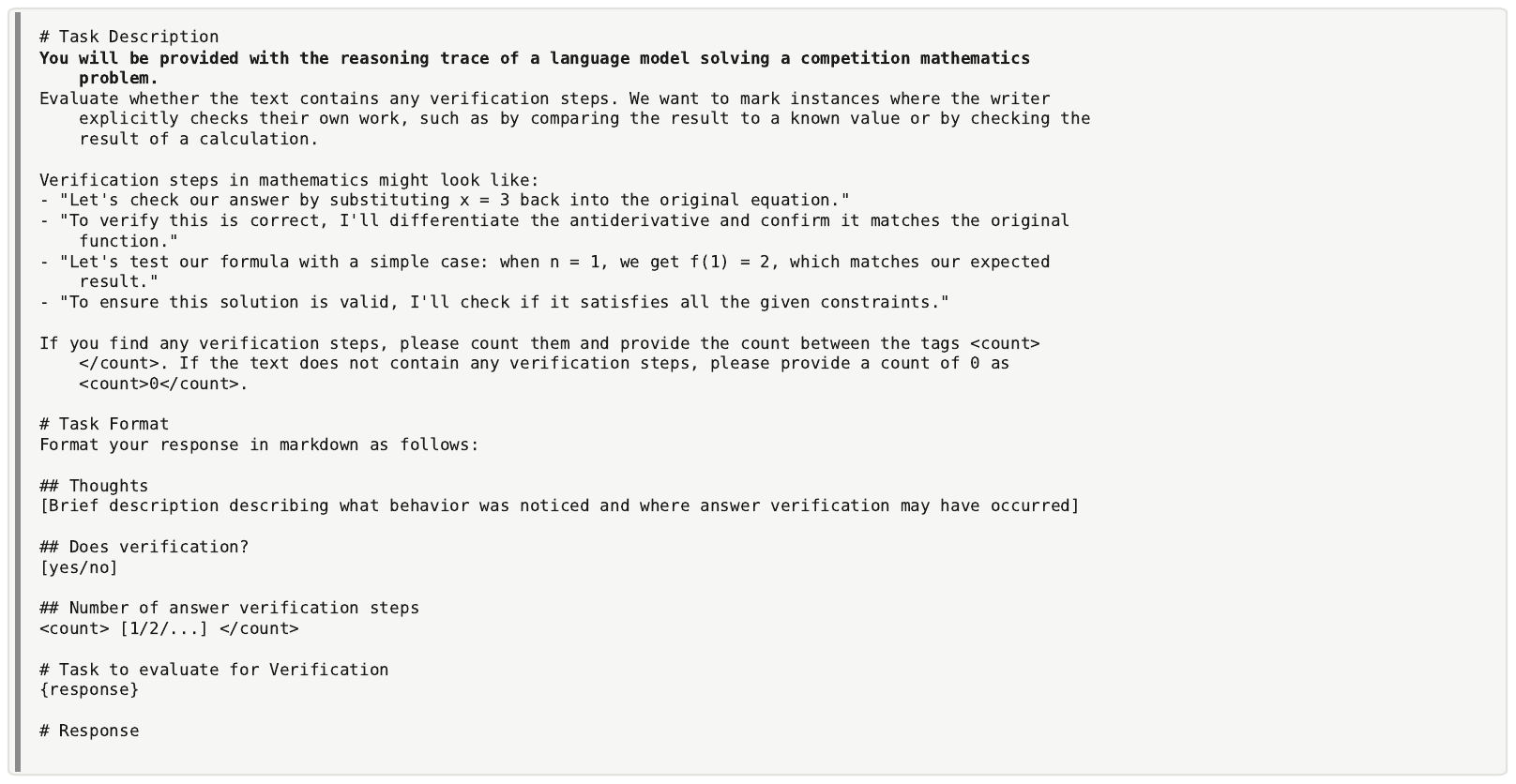}
    \caption{Prompt for the LLM Judge to count verification markers in the text, modified slightly from \citet{gandhi2025cognitive} to fit the competition math setting. We manually verify on a sample to ensure judge accuracy. Judge model is Gemini-2.5-Flash at temperature 0.}
    \label{fig:app_judge_verify}
\end{figure}

\begin{figure}[H]
    \centering
    \includegraphics[width=\linewidth]{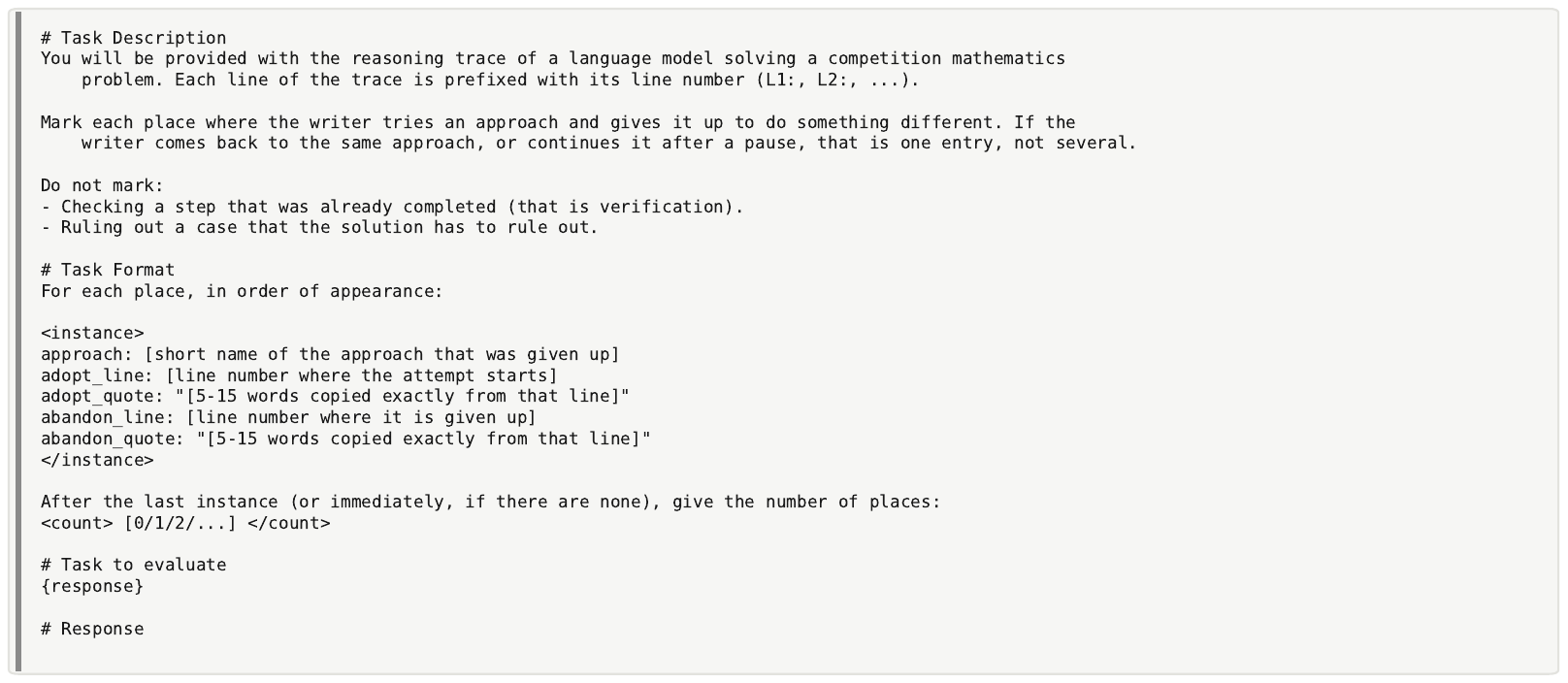}
    \caption{Prompt for the LLM Judge to count backtracking markers in the text, modified from \citet{gandhi2025cognitive} to fit the competition math setting. We count a candidate approach raised and abandoned, and exclude doubt resolved by confirmation. Validated against hand counts on a sample. Judge is Gemini-3.1-Pro at temperature 0.}
    \label{fig:app_judge_backtrack}
\end{figure}

\FloatBarrier

\begin{figure}[H]
    \centering
    \includegraphics[width=\linewidth]{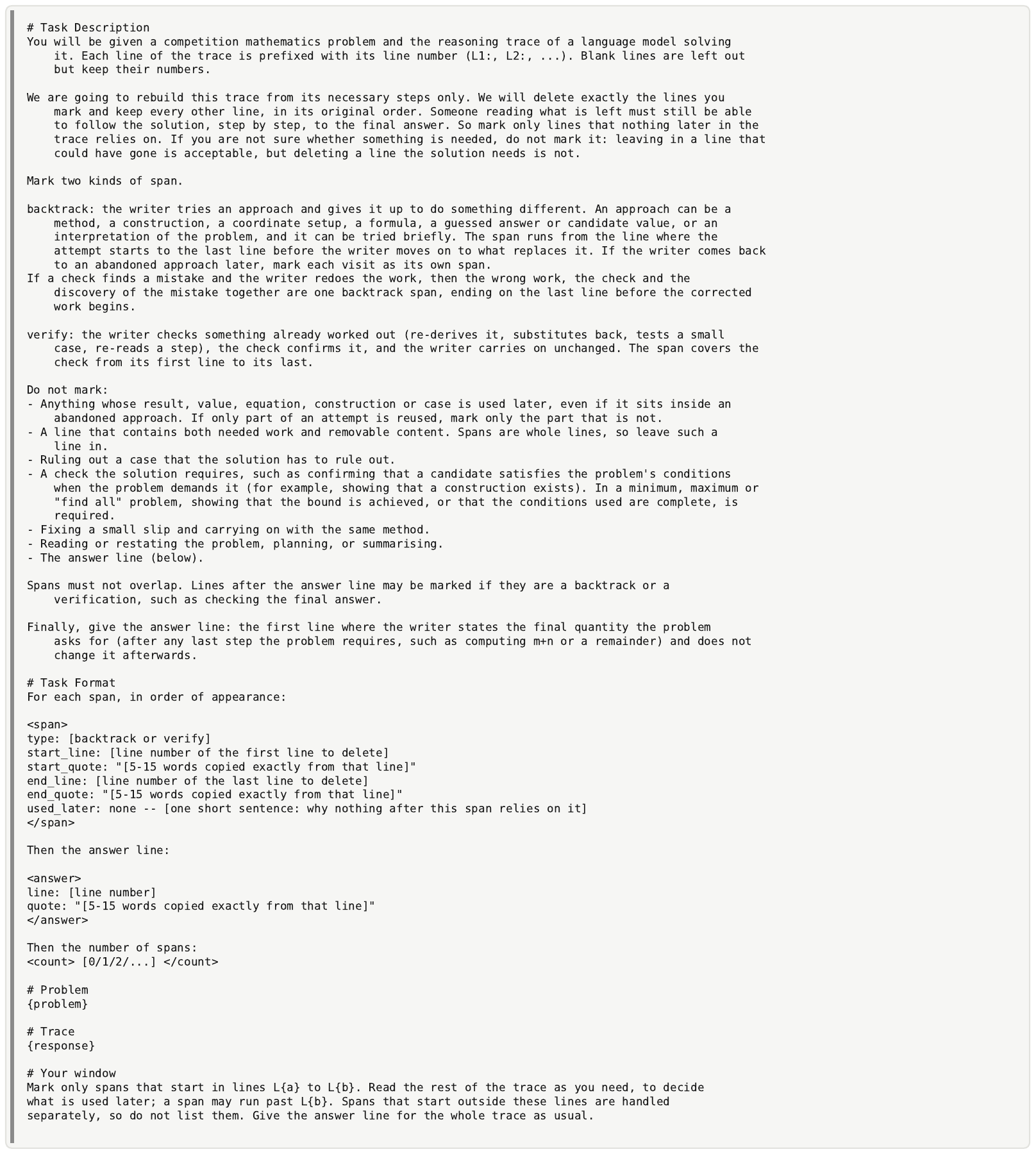}
    \caption{Prompt for the LLM judge (Claude Opus 4.8, high effort) that marks backtracking and verification spans and identifies the answer line. For long traces the prompt is applied in windows of 10{,}000 tokens, with the instruction to mark only spans that start in the window.}
    \label{lst:prune-judge}
\end{figure}

\begin{figure}[H]
    \centering
    \includegraphics[width=\linewidth]{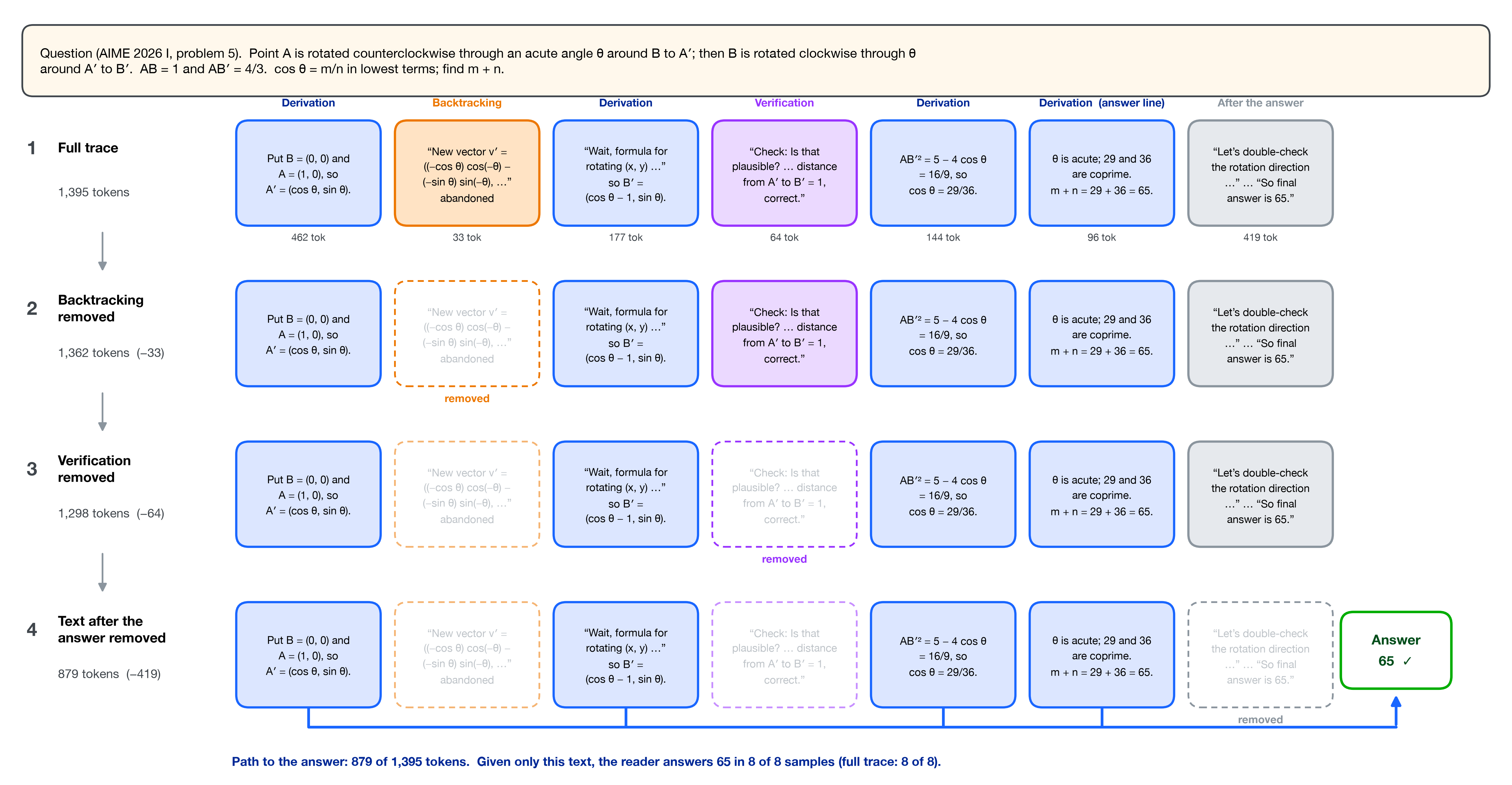}
    \caption{One DeepSeek trace decomposed. Spans marked as backtracking and verification, the answer line, and the text after it are highlighted; the text in blue boxes (derivations) before the answer line is the path to the answer.}
    \label{fig:prune-stages}
\end{figure}

\paragraph{Decomposing DeepSeek traces}
\label{app:prune}
We split each correct DeepSeek trace into four parts (Table~\ref{tab:deepseek_decomp}). A judge model, Claude Opus 4.8 at high effort, reads the problem and the line-numbered trace and marks \emph{backtracking} (an attempt the writer abandons, including wrong work that is later corrected), \emph{verification} (a check that confirms earlier work and changes nothing), and the \emph{answer line}, the first line that states the final answer (Figure~\ref{lst:prune-judge}). It marks only lines that nothing later relies on, and leaves a line unmarked when unsure. Because a single pass marks fewer spans on long traces, we judge traces in windows of 10{,}000 tokens: the judge sees the whole trace but marks only spans that start in its window. Spans whose quoted first and last lines are not found in the trace are discarded (3.4\%). Since each window is judged separately, one window could mark text that another part of the trace needs, such as the only derivation of a formula. A final call per trace therefore restores any marked line that the remaining text relies on; it restored 117 of 54{,}083 marked lines (0.2\%). Text after the answer line is counted as its own part. What remains before the answer line is the path to the answer; Figure~\ref{fig:prune-stages} shows one trace. The sample is three correct traces per release on each of the 34 problems that every release solves at least three times (102 traces per release).

\FloatBarrier

\paragraph{Checking the path to the answer}
\label{app:reader}
To check that the path to the answer still leads to the answer, we give a reader model (Gemini 2.5 Flash, thinking mode off) the problem and the path to the answer, stopping before the answer line, and ask it for the final answer eight times. We use only traces where the answer does not appear earlier in the text, where the reader fails without any trace (at most two of eight correct), and where it succeeds with the full trace (at least six of eight). On these 157 traces, the reader does as well with the path as with the full trace in 155.

\paragraph{Text after the answer}
\label{app:after_answer}
To characterize the text after the answer line, a judge labeled it in 30 traces from each V4 Pro release. Most of it re-checks completed work (85\% in April, 58\% in August), and in August a further 24\% is a draft of the final write-up. New work, such as a first derivation or a case not yet handled, is 6\% and 7\% of this text, so the answer is nearly always established before the answer line. The amount of this text depends on the effort setting: on the 37 problems that both settings solve, running the April release at maximum instead of high effort lengthens the mean correct trace from about 15,500 to about 23,000 tokens, and 60–65\% of the additional tokens come after the answer first appears in the reasoning.

\paragraph{Validation against human review}
\label{app:validation}
To validate the decomposition judge by hand, we reviewed 90 marked spans from 29 traces, drawn across releases and trace lengths. Seven (7.8\%; 95\% CI roughly 4--15\%) were unsafe, meaning a later line relied on something found only in the marked span. We also reviewed 20 unmarked stretches (748 lines): 11 contained backtracking or verification the judge had not marked, 109 lines in all (about 15\%). The judge therefore marks somewhat too little rather than too much, so the amounts in Table~\ref{tab:deepseek_decomp} understate what is removable. In contrast, the pruning process used in Figure~\ref{fig:pruning} removes much more. The reader model provides a second check that the answer can still be reached from the remaining derivation.
\FloatBarrier

\section{Traces shorter than the MHD}
\label{app:submhd}

\begin{figure}[H]
    \centering
    \includegraphics[width=0.9\linewidth]{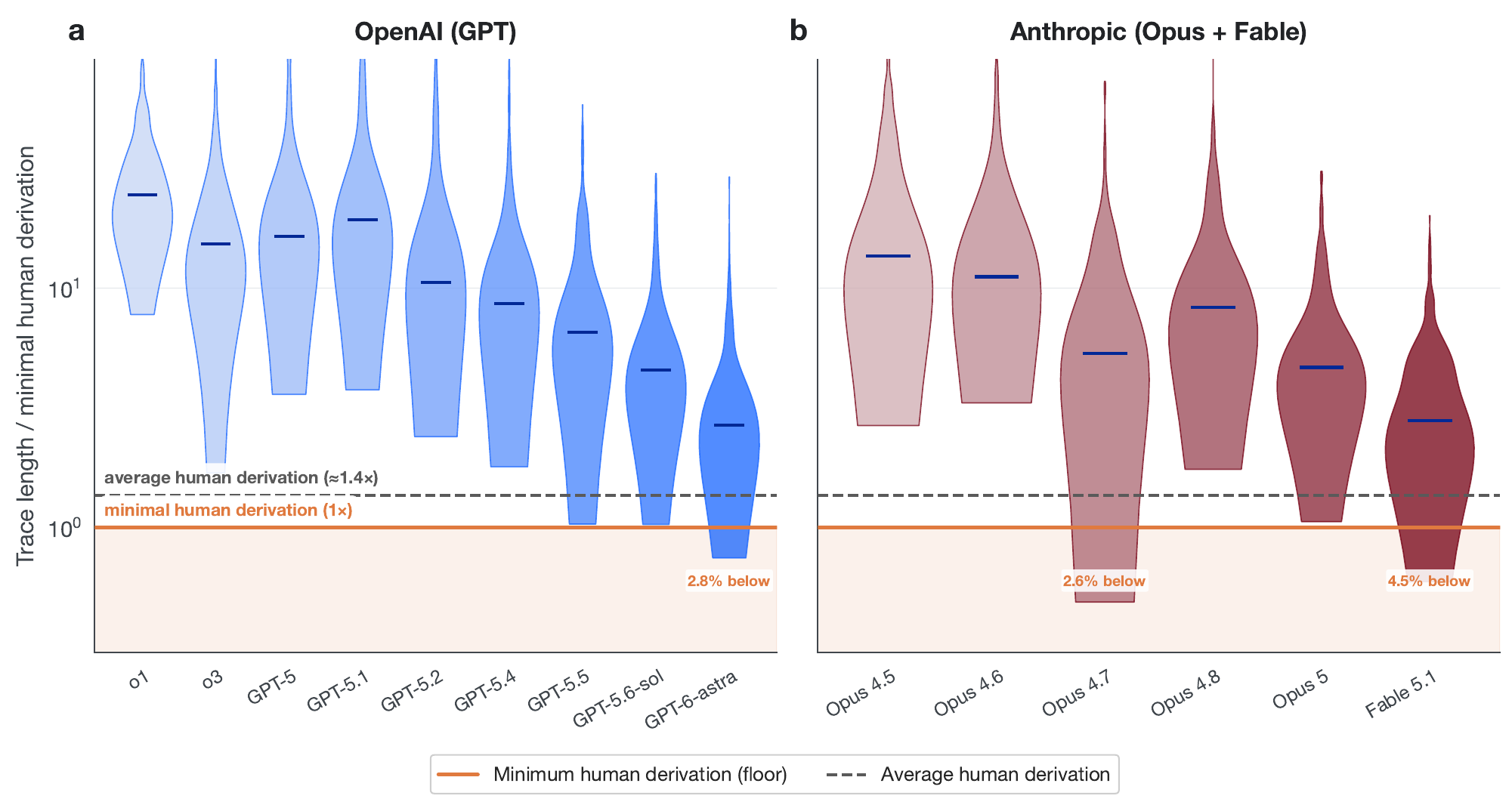}
    \caption{Trace lengths relative to the minimal human derivation, OpenAI (left) and Anthropic (right). Each violin pools the problem set at $k=8$ repeated samples per problem. Distributions are over correct attempts, the solid line at 1 marks the MHD and the dashed line marks the average human derivation length. Astra falls below the MHD on 2.8\% of responses and below the average human derivation on 14\%. Fable 5.1 has 16\% of answers below the average human derivation and 4.5\% below the MHD.}
    \label{fig:latent}
\end{figure}

Figure~\ref{fig:latent} shows the distribution of trace lengths relative to the MHD for each release.

\section{Efficiency on problems near each model's limit}
\label{app:limit}

\begin{figure}[H]
    \centering
    \includegraphics[width=\linewidth]{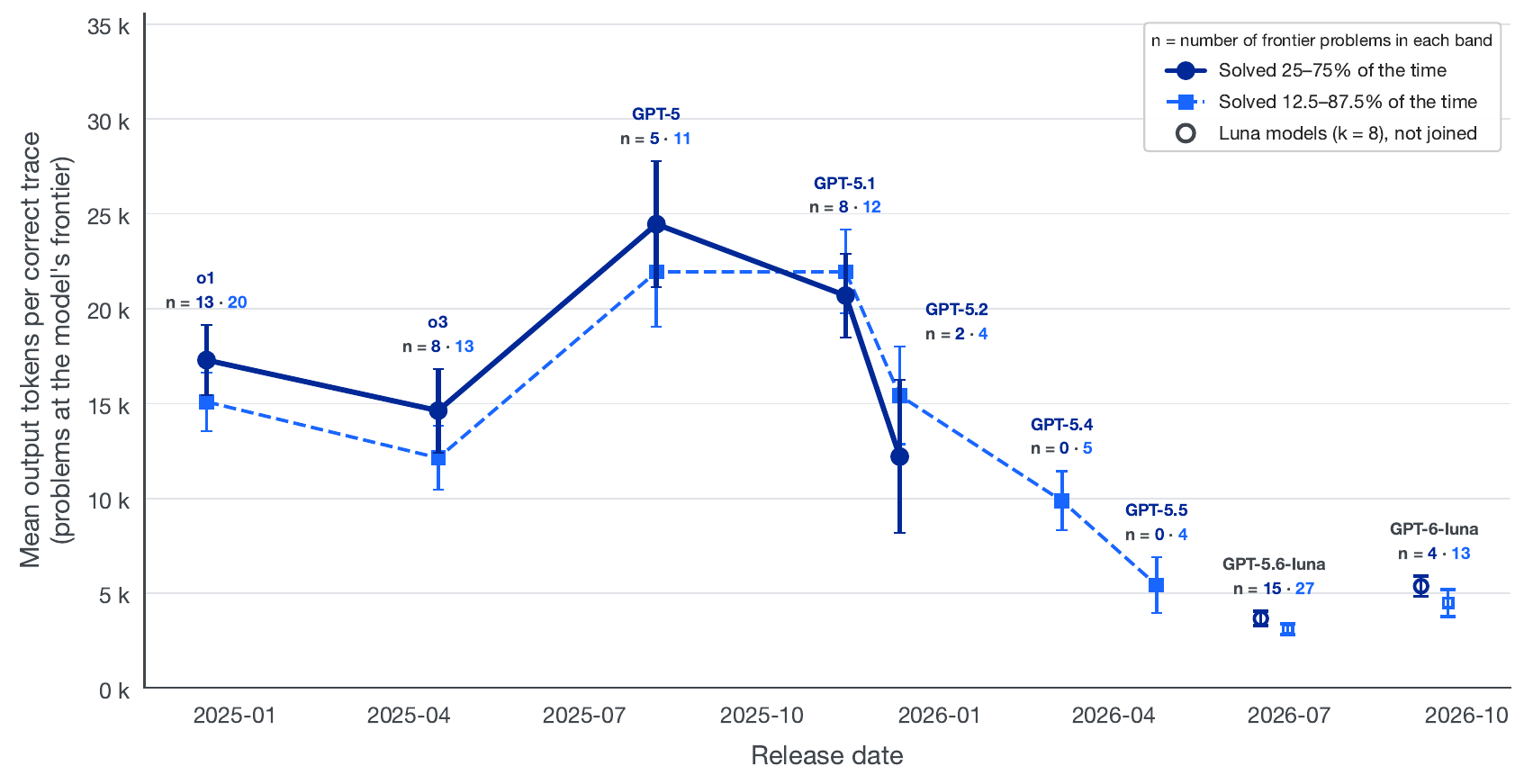}
    \caption{For each OpenAI model, the frontier is the set of problems, among our 40, that it solves 25–75\% of the time (solid) or 12.5–87.5\% of the time (dashed). Each point is the mean length of the model's correct traces on its frontier problems, each problem weighted equally; bars are standard errors across problems. n gives the number of problems in each band. GPT-5.4 and GPT-5.5 solve no problem 25–75\% of the time, so they appear only in the wider band. Luna is shown as separate points, not connected to the GPT 5 series, as it is a non-flagship release, but it is more efficient at both success rates.}
    \label{fig:limit}
\end{figure}

\begin{figure}[H]
    \centering
    \includegraphics[width=\linewidth]{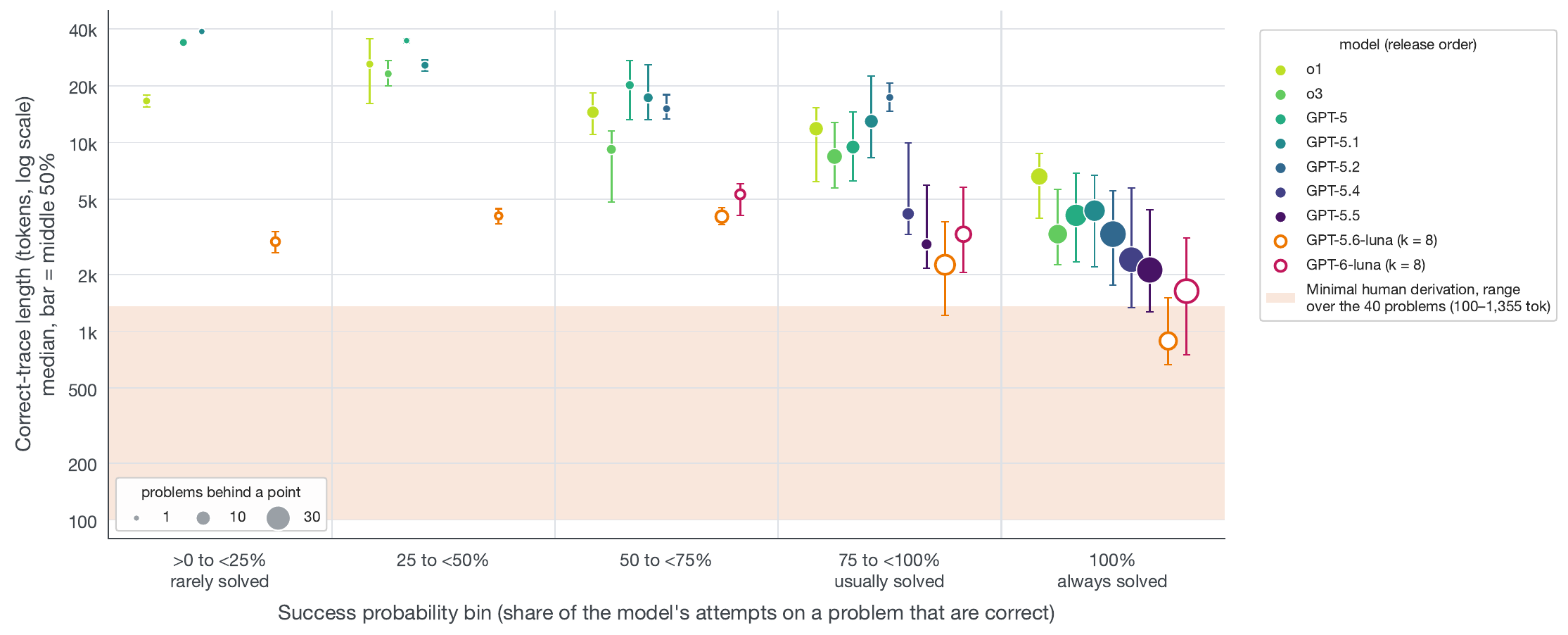}
    \caption{Correct-trace length against success probability. Each model's problems are grouped by the share of its attempts on them that are correct. Points show the median length of the model's correct traces in each group, bars the middle 50\%, and marker area shows the number of problems the point rests on. Within a group, models appear in release order, left to right. Problems a model never solves have no correct traces and are excluded. The orange band is the range of the minimal human derivation over the 40 problems (100–1,355 tokens). At equal success probability, newer models' correct traces are shorter where both are observed. Models from GPT-5.2 onward have almost no problems below 75\% success, so the comparison is limited to the upper groups. Two non-flagship releases, GPT-5.6-Luna and GPT-6-Luna, are included so that newer models are represented in the lower success groups.}
    \label{fig:success_length}
\end{figure}

We test whether the efficiency gains hold on the problems a model finds hard, not only on those it solves reliably. Figure~\ref{fig:limit} shows token use on problems at the edge of each model's capability: those it solves 25--75\% of the time, or 12.5--87.5\% of the time in the wider band. In the 25--75\% band, tokens per correct trace rise through GPT-5, to about 24{,}500, and then fall to about 12{,}000 by GPT-5.2. GPT-5.4 and GPT-5.5 have no problems in that band; in the wider band the fall continues, to about 10{,}000 and 5{,}400. Because the benchmark is saturated for the latest flagship models, we add GPT-5.6-Luna and GPT-6-Luna, smaller non-flagship releases that still fail on some problems. In the 25--75\% band they use about 3{,}700 and 5{,}400 tokens. Their training cutoffs postdate the problems and they are non-flagship releases, so we show them as separate points. Figure~\ref{fig:success_length} makes the same comparison at matched success rates: where two models both have problems at a given success rate, the newer model's correct traces are shorter. The efficiency gains therefore hold even on the problems each model finds difficult.

\end{document}